\documentclass{article}

\usepackage{microtype}
\usepackage{graphicx}
\usepackage{booktabs}
\usepackage{multirow}
\usepackage{xcolor}
\usepackage{capt-of}
\usepackage{hyperref}

\usepackage[accepted]{icml2025}
\makeatletter
\renewcommand{\ICML@appearing}{\textit{Preprint. Work in progress.}}
\renewcommand{\Notice@String}{\ICML@appearing}
\makeatother
\hypersetup{pdfsubject={Preprint}, pdfauthor={Dan Qiao}}

\usepackage{amsmath}
\usepackage{amssymb}
\usepackage{mathtools}
\usepackage{amsthm}
\usepackage[capitalize,noabbrev]{cleveref}

\theoremstyle{plain}

\theoremstyle{definition}

\theoremstyle{remark}

\icmltitlerunning{Weight-Space In-Context Reinforcement Learning}

\begin{document}

\twocolumn[
\icmltitle{Weight-Space In-Context Reinforcement Learning}

\icmlsetsymbol{corr}{*}

\begin{icmlauthorlist}
\icmlauthor{Dan Qiao}{sch1,corr}
\end{icmlauthorlist}

\vskip 0.05in
\begin{center}
School of Data Science, \\
The Chinese University of Hong Kong, Shenzhen, China
\end{center}


\icmlaffiliation{sch1}{School of Data Science, The Chinese University of Hong Kong, Shenzhen, China}
\icmlcorrespondingauthor{Dan Qiao}{danqiao@link.cuhk.edu.cn}

\icmlkeywords{In-Context Reinforcement Learning, Weight-Space Learning, Policy Generation, Meta-RL}

\vskip 0.14in
{\begin{center}
  {\includegraphics[width=0.92\textwidth]{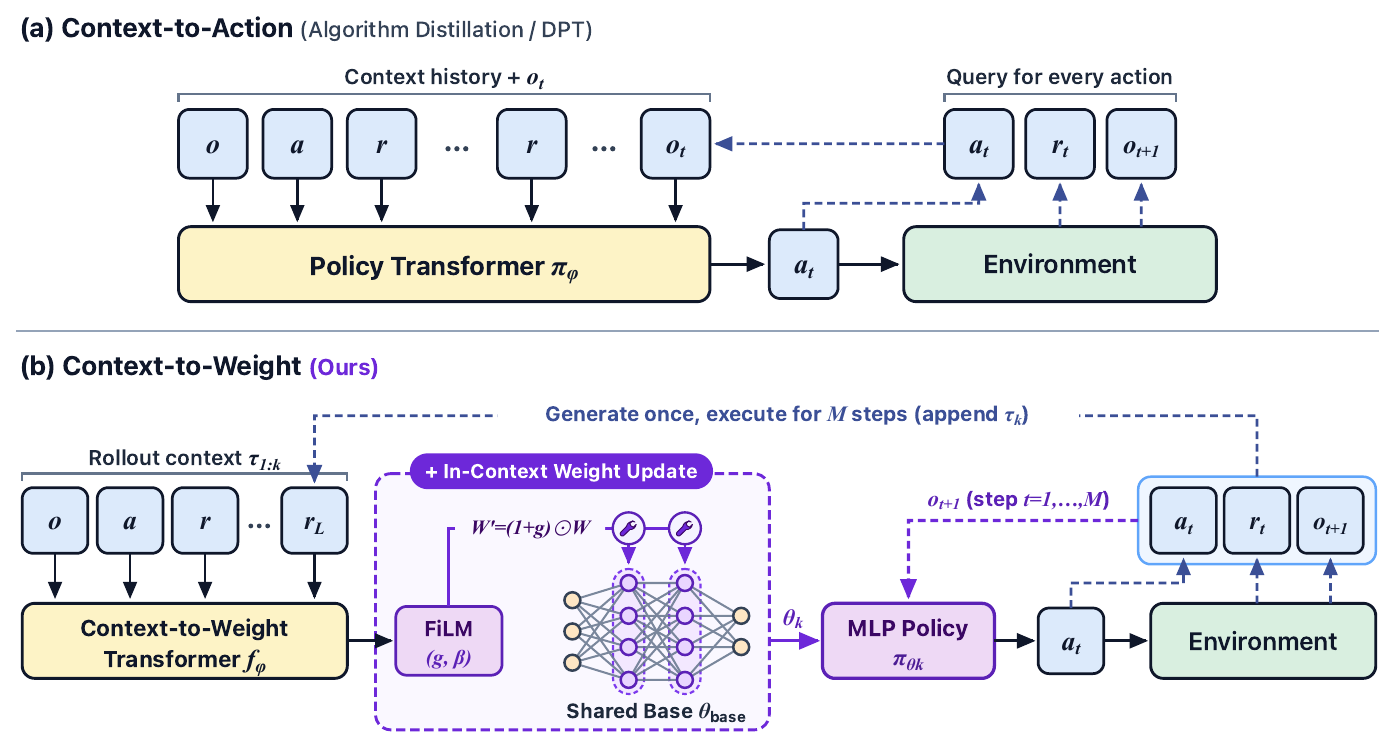}}
  \captionof{figure}{\textbf{Action-Space vs.\ Weight-Space In-Context Reinforcement Learning.} \emph{(a) Action-Space ICRL (AD / DPT / RAD):} the sequence policy $\pi_\phi$ remains inside the step-level control loop ($t=1,\dots,L$), invoking contextual inference on every action. \emph{(b) Weight-Space ICRL (Ours):} a frozen experience encoder reads raw interaction history $\tau_{1:k}$ only at adaptation boundaries and outputs parameters $\theta_k$ of a standalone lightweight MLP policy $\pi_{\theta_k}$ over a shared base $\theta_{\text{base}}$. For the next $M$ steps, $\pi_{\theta_k}$ acts independently with zero sequence-model overhead, while newly collected trajectories drive subsequent refreshes or direct online PPO continuation.}
  \label{fig:overview}
\end{center}}
\vskip 0.18in
]

\printAffiliationsAndNotice{}

\begin{abstract}
Supervised in-context reinforcement learning (ICRL) agents---such as Algorithm Distillation (AD), Decision-Pretrained Transformers (DPT), and Recurrent Algorithm Distillation (RAD)---invoke a sequence model at every control step, even when consecutive actions rely on the same task information.
We ask what happens when a context model trained purely on offline action trajectories produces an \emph{executable policy in weight space} rather than a single action, and how long that policy can act independently between refreshes.
In \textbf{Weight-Space In-Context Reinforcement Learning}, a frozen experience encoder maps raw interaction history $(s,a,r)$ into the parameters of a lightweight native MLP policy---unifying Folded Concat, Foldable FiLM, and Residual Full-Weight Linear Hypernetworks without critics or saved teacher weights.
Across 135 sealed unseen tasks in three continuous-control suites (5 meta-seeds), Periodic FiLM outperforms matched Action-DPT while achieving $47\times$--$60\times$ faster serial control ($24\times$--$44\times$ including simulation), and also exceeds Streaming DPT, RAD ($32\times$--$38\times$ faster serial control), Action-AD, and multi-task BC; on Meta-World ML1 \texttt{reach-v3} (50 unseen goals), Frozen FiLM reaches $53.0\%$ success versus $37.7\%$ for RAD and $32.3\%$ for DPT.
We further uncover two surprising empirical phenomena: (i) optimal refresh frequency reverses across regimes---a single update suffices on stationary HalfCheetah-Dynamics, whereas frequent updates are vital for sparse-reward exploration; and (ii) \textbf{Offline Likelihood--Control Misalignment}, whereby standard validation-NLL checkpoint selection reverses the ranking between a full-weight generator and Action-DPT on HalfCheetah-Velocity.
Finally, generated native policies initialize unmodified online PPO directly with zero extra distillation, beating post-hoc DPT distillation on all four continuation suites.
\end{abstract}

\section{Introduction}
\label{sec:intro}

Consider a locomotion agent trying to match an unknown target velocity on terrain with unknown friction.
Early rewards and transitions quickly reveal the underlying task, yet the agent's joint angles and velocities change continuously, demanding a new motor action at each control step.
Once the agent has inferred the task, how often should it re-consult its interaction history?
Across control and robotics, \textbf{the frequency at which an agent must act is often far higher than the frequency at which it must adapt.}

Offline in-context reinforcement learning (ICRL) \citep{moeini2025survey} achieves gradient-free test-time adaptation without online policy optimization \citep{schulman2017ppo} or bi-level meta-RL \citep{finn2017maml}.
Alongside critic-based RL-ICRL \citep{grigsby2024amago,tarasov2025qlearning,xu2026icql}, supervised offline ICRL trains causal sequence models purely on logged interaction histories---imitating RL improvement trajectories in Algorithm Distillation (AD) \citep{laskin2023algorithm}, predicting optimal endpoint actions in Decision-Pretrained Transformers (DPT) \citep{lee2023dpt}, or compressing long histories in Recurrent Algorithm Distillation (RAD) \citep{ma2026rad}.
Yet all of these methods share a rigid execution interface: \textbf{the context model predicts in action space}.
Even when an online protocol such as DPT updates its stored interaction context only once per episode, the Transformer must still be invoked at \emph{every single control step} to compute $a_t = F_\psi(\mathcal{H}, s_t)$.
The adapted policy exists only implicitly inside sequence activations: motor-control latency remains tied to contextual inference, and the adapted behavior cannot be exported as a standalone lightweight controller or handed directly to online RL.

This motivates a foundational shift in how we design supervised ICRL:
\begin{quote}
\emph{What should a supervised in-context learner produce from interaction experience---the next action, or an executable policy in weight space?}
\end{quote}
And once a policy is generated, a falsifiable scientific question immediately follows:
\emph{How long can that generated policy act effectively on its own before the agent must consult its experience again?}

Addressing these questions in closed-loop reinforcement learning is far from trivial, even though context-conditioned policy generation has strong roots in RL-trained hypernetwork meta-RL \citep{rakelly2019pearl,beck2023hypernetworks,beck2023recurrent,li2024r2pgo}.
First, supervised ICRL provides only raw trajectory tuples $(s_t, a_t, r_t)$ with \emph{no teacher weight labels and no critic}: \textbf{generating weights does not require supervising weights}, yet the model must discover a usable policy manifold purely through behavioral supervision.
Second, accurate offline action prediction does not guarantee stable closed-loop control under self-visited state distributions.
Third, unlike recent weight-space programming methods that map static text, documents, or instructions into parameters \citep{charakorn2025texttolora,charakorn2026doctolora,ren2026disc,bianchi2026wizard}, RL creates an active closed-loop feedback cycle,
\begin{equation}
    \mathcal{H}_k \;\longrightarrow\; \theta_k \;\longrightarrow\; \pi_{\theta_k} \;\longrightarrow\; \mathcal{H}_{k+1} \;\longrightarrow\; \theta_{k+1},
    \label{eq:feedback_loop}
\end{equation}
where generated weights determine what future experience and reward signals the agent will collect.

We study \textbf{Weight-Space In-Context Reinforcement Learning} (\cref{fig:overview}), which factorizes context-conditioned control into low-frequency parameter generation and high-frequency native policy execution:
\begin{equation}
    F_\psi(\mathcal{H}_k, s_t) \;\approx\; \pi_{G_\phi(E_\psi(\mathcal{H}_k))}(s_t), \qquad G_\phi \circ E_\psi : \mathcal{H} \to \Theta.
    \label{eq:intro_factorization}
\end{equation}
Our central principle is concise: \textbf{action supervision does not require action-space inference.}
Trained purely on offline trajectories via behavioral Action-NLL, a frozen hierarchical encoder $E_\psi$ and weight generator $G_\phi$ map interaction history $\mathcal{H}_k$ into an unmodified 5.7K-parameter native MLP $\pi_{\theta_k}$ that executes independently for $M$ steps with zero Transformer overhead.

Through systematic experiments across 135 sealed unseen continuous-control tasks (5 meta-seeds $\times$ 45 tasks across three suites), Meta-World ML1 manipulation, sparse multi-round exploration, and discrete diagnostics, we make four contributions:
\begin{enumerate}
    \item \textbf{A Policy-Level Design Space Unifying Foldable Generators:} We formalize supervised offline ICRL along orthogonal \emph{supervision-target} and \emph{prediction-space} axes and unify three parameterizations---\emph{Folded Concat}, \emph{Foldable FiLM}, and \emph{Residual Full-Weight Linear Hypernetworks}---into the exact same standalone native-MLP execution interface trained purely from $(s,a,r)$ trajectories.
    \item \textbf{Simultaneous Return and Latency Gains:} Across the 15 prespecified primary comparisons on our three sealed continuous-control suites, Periodic FiLM outperforms matched Action-DPT, Streaming DPT, RAD, Action-AD, and MT-BC with Bonferroni-corrected significance, achieving $47\times$--$60\times$ faster serial control than matched DPT ($24\times$--$44\times$ with simulation) and $32\times$--$38\times$ faster serial control than RAD, and wins both rows of a controlled $2\times 2$ objective$\times$prediction-space factorial. Separately on Meta-World ML1 \texttt{reach-v3}, Frozen and Periodic FiLM achieve $53.0\%$ and $48.6\%$ success versus $37.7\%$ for RAD ($11.5\times$--$13.0\times$ slower) and $32.3\%$ for DPT.
    \item \textbf{Regime-Dependent Refresh Dynamics and Honest Boundaries:} Sweeping refresh intervals $M \in [100, \infty)$ across 104 regime$\times$model$\times M$ cells confirms exact latency amortization ($<0.003$\,ms max error) alongside an opposite behavioral trade-off: a single update suffices on stationary HalfCheetah-Dynamics, whereas frequent updates ($M=200$) are vital for sparse exploration (where shallow Folded Concat collapses). Reward-only swaps ($-31.0$\,pp on Meta-World \texttt{Reach}) verify genuine reward internalization, while Dark Room, $L=500$ \texttt{Reach}, and unreset velocity reversals delineate where step-level memory or resets remain necessary.
    \item \textbf{Offline Likelihood--Control Misalignment and Seamless Online Continuation:} We show that standard validation-NLL early stopping can reverse both generator rankings and the comparison between a full-weight generator and Action-DPT on HalfCheetah-Velocity (flipping $-133$ behind to $+1{,}089$ ahead), isolating the mechanism via training dynamics and mean$\times$std swaps. Finally, generated native MLPs plug directly into stock online PPO with zero extra distillation, outperforming 1,500-step post-hoc DPT distillation across all four continuation suites.
\end{enumerate}

\section{Problem Formulation and Temporal Decoupling}
\label{sec:formulation}

\paragraph{Supervised Offline ICRL Setup.}
Consider a distribution $p(\mathcal{T})$ over Markov decision processes $\mathcal{T} = (\mathcal{S}, \mathcal{A}, P_{\mathcal{T}}, R_{\mathcal{T}}, \gamma)$ sharing state and action spaces while varying in reward goals or transition dynamics.
During offline meta-training, the learner observes only logged interaction trajectories $\mathcal{H} = \{(s_t, a_t, r_t)\}_{t=1}^{T}$ produced by source RL runs (e.g., PPO \citep{schulman2017ppo} or SAC \citep{haarnoja2018sac}) on training tasks $\mathcal{T} \sim p_{\text{train}}(\mathcal{T})$.
Strictly matching the supervised offline ICRL setting \citep{laskin2023algorithm,lee2023dpt}, meta-training uses \textbf{no critic, no online environment queries, and no saved teacher network checkpoints}.
At test time, all meta-parameters remain frozen; on an unseen task $\mathcal{T}_{\text{new}}$ (\texttt{TEST} or \texttt{OOD}), the agent adapts purely from newly gathered trajectories without test-time gradients.

\paragraph{Orthogonal Design Space.}
Existing supervised ICRL methods entangle two independent axes: \emph{supervision target} (imitating learning histories as in AD, versus imitating optimal endpoint actions as in DPT) and \emph{prediction space} (invoking a sequence model for step-level actions versus generating executable policy weights).
\cref{tab:taxonomy} separates these two axes into a $2\times 2$ design space; history-compression mechanisms such as RAD \citep{ma2026rad} form an orthogonal third axis (\emph{experience representation}) and serve as our primary long-context action-space baseline alongside matched-target Action-DPT and Action-AD.

\begin{table}[t]
\caption{Orthogonal design space of supervised offline ICRL (supervision target $\times$ prediction space). History compression (e.g., RAD) acts along a third orthogonal axis.}
\label{tab:taxonomy}
\vskip 0.06in
\begin{center}
\resizebox{\columnwidth}{!}{%
\begin{tabular}{lll}
\toprule
\textbf{Supervision Target} & \textbf{Action Space} & \textbf{Weight Space (Ours)} \\
\midrule
Learning History & Action-AD \citep{laskin2023algorithm} & History Weight-Space \\
Endpoint Expert & Action-DPT \citep{lee2023dpt} & \textbf{Endpoint Weight-Space} \\
\bottomrule
\end{tabular}}
\end{center}
\vskip -0.15in
\end{table}

\paragraph{Cost Amortization Model vs.\ Behavioral Hypothesis.}
Even when an action-space method such as DPT refreshes its stored context only at episode boundaries, it still pays sequence-model query latency $C_{\text{query}}(L)$ on \emph{every action}.
By contrast, when a weight-space learner generates a standalone policy $\theta_k$ once every $M$ control steps, average per-action compute obeys an exact \textbf{cost amortization model}:
\begin{equation}
    C_{\text{WS}}(M) \;=\; C_{\text{policy}} + \frac{C_{\text{gen}}}{M} \;\;\ll\;\; C_{\text{AS}}(L) = C_{\text{query}}(L),
    \label{eq:cost_law}
\end{equation}
where $C_{\text{policy}}$ is a single lightweight MLP forward pass and $C_{\text{gen}}$ is the one-time cost of encoding $\mathcal{H}_k$ and updating $\theta_k$ (note that synchronous updates incur a single $C_{\text{gen}}$ pause every $M$ steps, which can be overlapped asynchronously in real-time controllers).

Importantly, \cref{eq:cost_law} governs \emph{compute}, not return.
How control quality responds to $M$ is a separate \textbf{behavioral hypothesis} that we test empirically in \cref{sec:exp_refresh}:
when early experience identifies a stationary task, infrequent refreshes should preserve---or even stabilize---closed-loop control by avoiding noisy context re-estimation;
when new transitions carry task-critical discoveries (such as sparse-reward exploration or rapid intra-episode memory), small $M$ or recurrent state becomes essential.

\section{Weight-Space In-Context Reinforcement Learning}
\label{sec:method}

Weight-Space ICRL factorizes context-conditioned control into low-frequency parameter generation and high-frequency native MLP execution over each $M$-step interval:
\begin{equation}
\begin{aligned}
    c_k &= E_\psi(\mathcal{H}_k) \in \mathbb{R}^{d}, \qquad
    \theta_k = G_\phi(c_k; \theta_{\text{base}}), \\
    a_t &\sim \pi_{\theta_k}(s_t), \qquad t = 1, \dots, M.
\end{aligned}
\label{eq:pipeline}
\end{equation}
Complete training and deployment pseudocode is given in \cref{alg:ws_icrl} (\cref{app:algorithm}).

\subsection{Hierarchical Trajectory Encoder}
\label{sec:encoder}
To process multi-thousand-step continuous-control histories without quadratic token overhead, $E_\psi$ encodes raw transitions $(s_t, a_t, r_t)$ hierarchically: a transition MLP embeds each step, temporal pooling aggregates fixed-stride chunk tokens, and a 4-layer Transformer encoder with attention pooling outputs a compact experience representation $c_k \in \mathbb{R}^{d}$ ($d=128$ across all continuous suites).
No task IDs, reward equations, or teacher parameter tokens are ever passed to $E_\psi$.

\subsection{Unified Family of Foldable Weight Generators}
\label{sec:generators}
The shared learnable base $\pi_{\theta_{\text{base}}}$ is a standard two-layer $\tanh$ Gaussian MLP actor ($\mathrm{obs\_dim} \to 64 \to 64 \to \mathrm{act\_dim}$; 5,708 parameters on HalfCheetah, 18--23\,KB serialized) with state-independent log-standard-deviation $\log\sigma$.
Within any $M$-step interval where $c_k$ is fixed, three distinct parameterizations fold \emph{algebraically and exactly} into this identical unmodified native MLP (\cref{tab:generators}):

\begin{table*}[t]
\caption{Unified family of foldable weight generators in Weight-Space ICRL. All three share the identical $d=128$ context bottleneck (measured numerical rank 128) and export unmodified 5.7K-parameter native MLPs with zero sequence-model runtime dependency.}
\label{tab:generators}
\vskip 0.06in
\begin{center}
\resizebox{\textwidth}{!}{%
\begin{tabular}{llllp{5.4cm}}
\toprule
\textbf{Generator $G_\phi$} & \textbf{Parameterization over $\theta_{\text{base}}$} & \textbf{Subspace Structure} & \textbf{Native Folding} & \textbf{Empirical Profile (\cref{sec:experiments})} \\
\midrule
\textbf{Folded Concat} & $b'_1 = b_1 + W_c c_k$, $\;\log\sigma' = \log\sigma + \delta_\sigma(c_k)$ & Layer-1 bias shift only & Exact & Simplest special case; trails on complex dynamics and collapses on sparse exploration \\
\textbf{Foldable FiLM} & $W'_l = (1+g_l)\odot W_l$, $\;b'_l = (1+g_l)\odot b_l + \beta_l$ & Multi-layer affine & Exact ($7.45\times 10^{-9}$) & Broadly robust; leads Meta-World \texttt{Reach}, PointMass, and selection stability \\
\textbf{Full-Wt Linear Hyper} & $\theta_k = \theta_{\text{base}} + A c_k + b$ & Rank-128 affine residual & Direct & Strongest on HalfCheetah and sparse exploration once NLL misalignment is resolved \\
\bottomrule
\end{tabular}}
\end{center}
\vskip -0.15in
\end{table*}

\paragraph{1. Folded Concat (Layer-1 Bias Folding).}
A context-conditioned MLP taking $[s_t, c_k]$ computes $h_1 = \sigma(W_s s_t + W_c c_k + b_1)$.
Because $c_k$ is fixed for $M$ steps, $W_c c_k$ folds exactly into the first-layer bias:
\begin{equation}
    W_s s_t + W_c c_k + b_1 \;=\; W_s s_t + b'_1, \qquad b'_1 = b_1 + W_c c_k,
\end{equation}
alongside a context-modulated log-std offset $\delta_\sigma(c_k)$.
Thus, a cached context-conditioned MLP is algebraically equivalent to the shallowest special case of Weight-Space ICRL---modifying only layer-1 biases and action scale.

\paragraph{2. Foldable FiLM (Multi-Layer Structured Modulation).}
Zero-initialized linear heads predict per-layer multiplicative scales $g_l(c_k)$ and additive shifts $\beta_l(c_k)$ \citep{perez2018film}, which fold directly into every linear layer before rollout:
\begin{equation}
    W'_l = (1 + g_l) \odot W_l, \qquad b'_l = (1 + g_l) \odot b_l + \beta_l,
\end{equation}
matching unfolded execution to FP32 precision (maximum action discrepancy $7.45 \times 10^{-9}$).

\paragraph{3. Residual Full-Weight Linear Hypernetwork.}
Following \citet{beck2023hypernetworks}, a zero-initialized linear projection predicts an unconstrained residual over all actor parameters:
\begin{equation}
    \theta_k \;=\; \theta_{\text{base}} + A c_k + b, \qquad c_k \in \mathbb{R}^{128}.
\end{equation}
Because $c_k \in \mathbb{R}^{128}$, both Foldable FiLM and the Full-Weight Linear Hypernetwork span affine weight subspaces of identical numerical rank (verified to be 128 in trained checkpoints).
Comparing all three generators under an identical encoder, data split, and refresh interval therefore cleanly isolates how \emph{weight-space parameterization} affects closed-loop adaptability beyond context caching alone.

\subsection{Generating Weights Without Supervising Weights}
\label{sec:objective}
We train $(\psi, \phi, \theta_{\text{base}})$ end-to-end purely from offline trajectory transitions by minimizing Gaussian action negative log-likelihood (Action-NLL):
\begin{equation}
    \mathcal{L}(\psi,\phi,\theta_{\text{base}}) \;=\; \mathbb{E}_{\mathcal{T},\,\mathcal{H}_k,\,(s,a)\sim\mathcal{D}_{\text{tgt}}}\!\left[-\log \pi_{G_\phi(E_\psi(\mathcal{H}_k))}(a \mid s)\right].
    \label{eq:nll_loss}
\end{equation}
Endpoint supervision samples $(s,a)$ from late-stage rollouts; learning-history supervision (\cref{sec:exp_main}) samples $(s,a)$ from subsequent improvement rounds.
In controlled loss ablations (\cref{app:recipe}), pure trajectory Gaussian NLL ($-879.6$ Dynamics / $-977.5$ Velocity) outperforms deterministic Action-MSE ($-1424.2$ / $-1857.2$) and matches or exceeds privileged teacher-distribution Action-KL ($-1092.7$ / $-1063.7$) without storing any teacher weights or distribution parameters.

Conversely, in preliminary diagnostics spanning 348 calibrated runs with pretrained weight models (\emph{Theta}; \citet{weightspacelabs2026theta}), direct Weight-MSE regression, and Weight-Space DAgger (\cref{app:theta}), supervising or recursively feeding unaligned raw weights systematically destabilized closed-loop control (e.g., feeding raw weights into History FiLM drops Dynamics return from $-836.1$ to $-1846.4$).
End-to-end behavioral NLL over a shared learnable base bypasses parameter-alignment ambiguity (such as permutation symmetry \citep{ainsworth2023rebasin}) and lets the generator learn a smooth, executable parameter subspace directly from interaction behavior.

\section{Experiments}
\label{sec:experiments}

We organize our empirical study around four questions following our two-tier thesis:
(1) Can standalone policies generated in weight space match or outperform step-level action inference (\cref{sec:exp_main})?
(2) How long can a generated policy act independently, and when does it need fresh experience (\cref{sec:exp_refresh})?
(3) Can standard offline model selection reverse the comparison between weight-space and action-space ICRL (\cref{sec:exp_misalignment})?
(4) What new downstream capabilities do executable native weights unlock (\cref{sec:exp_continuation})?

\subsection{Can Generated Policies Compete with Step-Level Action Inference?}
\label{sec:exp_main}

\paragraph{Sealed Benchmark Protocol.}
We construct a strictly sealed continuous-control benchmark across three suites: \textbf{HalfCheetah-Dynamics} ($L=1{,}000$; unseen velocity, mass, and friction), \textbf{HalfCheetah-Velocity} ($L=1{,}000$; unseen target velocity), and \textbf{Dense PointMass} ($L=200$).
Each suite evaluates \textbf{45 sealed unseen tasks} (30 \texttt{TEST} + 15 \texttt{OOD}) across \textbf{5 independent meta-seeds}---135 sealed unseen tasks in total---with zero overlap against training or validation tasks.
All nine methods train on identical offline PPO trajectories and are evaluated under a 32k interaction budget: four Weight-Space variants (\textbf{Frozen FiLM} probing 4k steps then freezing, \textbf{Periodic FiLM}, \textbf{Full-Wt Linear Hyper}, and \textbf{Folded Concat}, each refreshing every 4k steps) and five baselines (\textbf{Matched Action-DPT} with identical endpoint labels, \textbf{Streaming Action-DPT}, official-code \textbf{RAD} \citep{ma2026rad}, \textbf{Action-AD} \citep{laskin2023algorithm}, and context-free \textbf{Multi-Task BC}).
All timing uses exclusive batch-1 serial execution on dedicated hardware (\cref{app:hygiene}), reporting both controller-only and end-to-end (with simulation) latency.
Statistical intervals use 50,000-resample joint task$\times$seed paired bootstrap with Bonferroni simultaneous 95\% CIs across all 15 prespecified primary comparisons (\cref{app:hygiene}).
We also evaluate all nine methods on \textbf{Meta-World ML1} \citep{yu2020metaworld} (\texttt{reach-v3} and \texttt{coffee-button-v3}, 45 train / 5 val / 50 unseen test goals, 3 seeds, $L=100$).

\begin{table*}[t]
\caption{\textbf{Sealed 5-seed $\times$ 45-task continuous-control benchmark} (\texttt{Fixed-Last} protocol, 135 sealed unseen tasks). Returns show last-4k per-episode mean $\pm$ seed SD across all 45 tasks (\texttt{TEST}/\texttt{OOD} means in parentheses; higher is better). Latencies report exclusive batch-1 serial ms/step across Dynamics / Velocity / PointMass.}
\label{tab:main_sealed}
\vskip 0.06in
\begin{center}
\resizebox{\textwidth}{!}{%
\begin{tabular}{lcccccc}
\toprule
\textbf{Method} & \textbf{HC-Dynamics} & \textbf{HC-Velocity} & \textbf{Dense PointMass} & \textbf{Ctrl Latency (ms)} & \textbf{+Env Latency (ms)} & \textbf{Speedup vs.\ DPT} \\
 & All 45 (\texttt{TEST}/\texttt{OOD}) & All 45 (\texttt{TEST}/\texttt{OOD}) & All 45 (\texttt{TEST}/\texttt{OOD}) & Dyn / Vel / Pt & Dyn / Vel / Pt & Ctrl / +Env \\
\midrule
\multicolumn{7}{l}{\emph{Weight-Space ICRL --- Standalone 5.7K-Parameter Native MLP Execution (Ours)}} \\
\textbf{Frozen FiLM} (4k $\to$ freeze) & $\mathbf{-791.9 \pm 71}$ ($-769$/$-838$) & $-1153.3 \pm 167$ ($-717$/$-2027$) & $\mathbf{-69.7 \pm 2.5}$ ($-58$/$-92$) & 0.054 / 0.054 / 0.045 & 0.121 / 0.118 / 0.065 & \textbf{60--76$\times$} / 28--53$\times$ \\
\textbf{Periodic FiLM} (refresh / 4k) & $-944.7 \pm 57$ ($-923$/$-988$) & $-1077.1 \pm 155$ ($-716$/$-1799$) & $-86.9 \pm 30.0$ ($-74$/$-113$) & 0.069 / 0.064 / 0.057 & 0.141 / 0.129 / 0.078 & \textbf{47--60$\times$} / 24--44$\times$ \\
\textbf{Full-Wt Linear Hyper} (4k) & $-833.3 \pm 82$ ($-738$/$-1024$) & $\mathbf{-843.9 \pm 33}$ ($-557$/$-1417$) & $-112.8 \pm 43.1$ ($-88$/$-163$) & 0.065 / 0.065 / 0.057 & 0.132 / 0.129 / 0.078 & \textbf{50--60$\times$} / 26--44$\times$ \\
Folded Concat (refresh / 4k) & $-1177.0 \pm 56$ ($-1159$/$-1214$) & $-1248.1 \pm 172$ ($-839$/$-2066$) & $-112.4 \pm 16.0$ ($-98$/$-140$) & 0.069 / 0.064 / 0.056 & 0.147 / 0.133 / 0.077 & 47--61$\times$ / 23--45$\times$ \\
\midrule
\multicolumn{7}{l}{\emph{Action-Space ICRL and Non-Adaptive Baselines}} \\
Matched Action-DPT & $-1517.9 \pm 100$ ($-1586$/$-1383$) & $-1933.2 \pm 144$ ($-1658$/$-2484$) & $-345.4 \pm 172$ ($-370$/$-297$) & 3.253 / 3.238 / 3.399 & 3.396 / 3.370 / 3.449 & 1.0$\times$ / 1.0$\times$ \\
Streaming Action-DPT & $-1525.8 \pm 50$ ($-1603$/$-1371$) & $-1910.0 \pm 214$ ($-1618$/$-2493$) & $-694.4 \pm 246$ ($-740$/$-604$) & 5.500 / 5.449 / 5.805 & 5.644 / 5.580 / 5.855 & 0.6$\times$ / 0.6$\times$ \\
RAD \citep{ma2026rad} & $-1635.1 \pm 19$ ($-1682$/$-1541$) & $-2268.3 \pm 47$ ($-1652$/$-3501$) & $-783.0 \pm 96$ ($-755$/$-839$) & 2.202 / 2.198 / 2.172 & 2.342 / 2.336 / 2.222 & 1.5$\times$ / 1.5$\times$ \\
Action-AD \citep{laskin2023algorithm} & $-1576.3 \pm 30$ ($-1651$/$-1428$) & $-2226.4 \pm 47$ ($-1630$/$-3420$) & $-994.8 \pm 111$ ($-939$/$-1107$) & 2.853 / 2.875 / 2.836 & 2.999 / 3.021 / 2.885 & 1.1$\times$ / 1.1$\times$ \\
Multi-Task BC (no context) & $-1486.8 \pm 9$ ($-1559$/$-1343$) & $-2369.3 \pm 34$ ($-1841$/$-3427$) & $-863.7 \pm 10$ ($-774$/$-1043$) & 0.053 / 0.052 / 0.043 & 0.124 / 0.118 / 0.063 & 61--79$\times$ / 27--55$\times$ \\
\bottomrule
\end{tabular}}
\end{center}
\vskip -0.15in
\end{table*}

\begin{figure*}[t]
\vskip 0.04in
\begin{center}
\centerline{\includegraphics[width=0.95\textwidth]{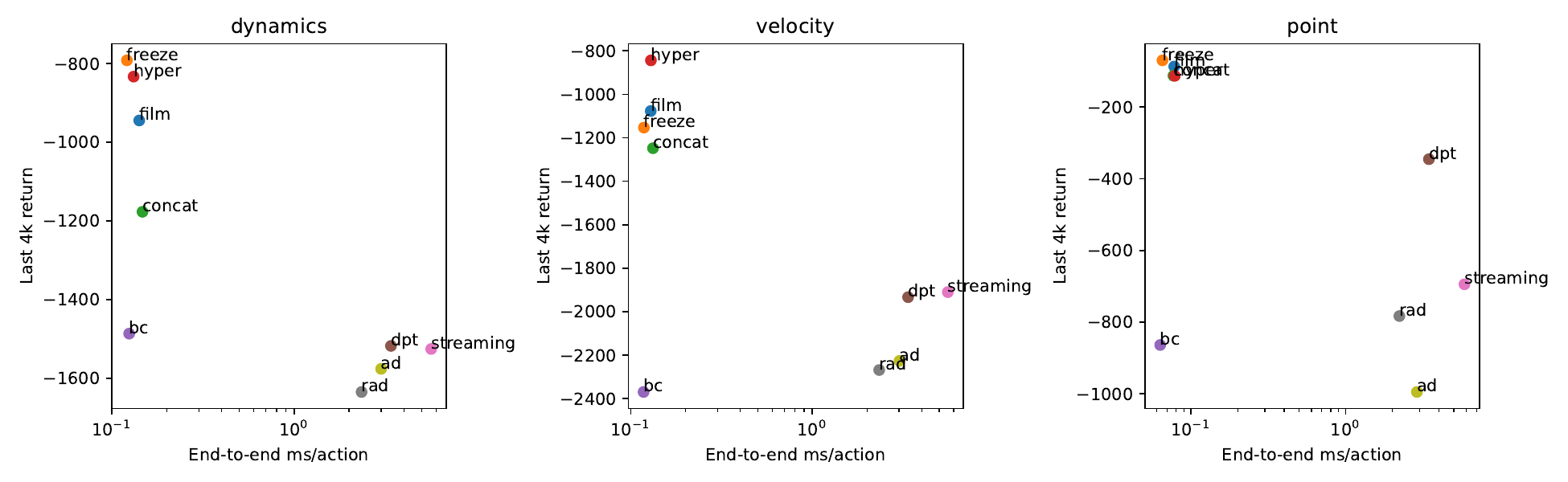}}
\caption{\textbf{Return--Latency Pareto frontier across 135 sealed unseen tasks (5 meta-seeds, \texttt{Fixed-Last}).} Weight-Space ICRL methods occupy the upper-left frontier, simultaneously achieving higher closed-loop returns and far lower serial control latency (Periodic FiLM: $47\times$--$60\times$ faster than Matched DPT and $32\times$--$38\times$ faster than RAD; $24\times$--$44\times$ and $17\times$--$29\times$ including simulation).}
\label{fig:pareto}
\end{center}
\vskip -0.15in
\end{figure*}

\paragraph{Simultaneous Return and Latency Dominance.}
\cref{tab:main_sealed} and \cref{fig:pareto} demonstrate that decoupling control from contextual inference yields both higher returns and far lower latency.
Under both \texttt{Fixed-Last} and \texttt{Online-VAL} selection (\cref{app:full_sealed}), Periodic FiLM outperforms Matched DPT, Streaming DPT, RAD, Action-AD, and MT-BC on \textbf{all three suites} with \textbf{Bonferroni simultaneous 95\% CIs strictly excluding zero}:
HC-Dynamics $+573.2$ $[+218, +998]$ vs.\ DPT and $+690.4$ $[+445, +950]$ vs.\ RAD;
HC-Velocity $+856.2$ $[+324, +1337]$ vs.\ DPT and $+1191.2$ $[+818, +1499]$ vs.\ RAD;
Dense PointMass $+258.5$ $[+54, +541]$ vs.\ DPT and $+696.1$ $[+537, +849]$ vs.\ RAD.
In serial execution, Periodic FiLM runs \textbf{$47\times$--$60\times$ faster} than Matched DPT ($24\times$--$44\times$ with simulation) and \textbf{$32\times$--$38\times$ faster} than RAD ($17\times$--$29\times$ with simulation); under a fixed 60-second wall-clock budget, Weight-Space models execute 510k--570k interactions versus $\sim$20k for DPT/RAD ($>20\times$, \cref{app:wallclock}).
On Meta-World ML1 (\cref{tab:metaworld}), Frozen and Periodic FiLM achieve \textbf{53.0\%} and \textbf{48.6\%} success on \texttt{reach-v3} versus 37.7\% RAD and 32.3\% DPT at $11.5\times$--$13.0\times$ lower latency than RAD (all strong methods saturate \texttt{coffee-button-v3} at $\ge 99.8\%$).

\begin{table}[t]
\caption{\textbf{Meta-World ML1} (50 unseen goals, 3 seeds, 45/5 train/val split, \texttt{Fixed-Last} final-25-episode success and last-4k return).}
\label{tab:metaworld}
\vskip 0.06in
\begin{center}
\resizebox{\columnwidth}{!}{%
\begin{tabular}{lcccc}
\toprule
\textbf{Method} & \textbf{Reach Succ.} & \textbf{Reach Ret.} & \textbf{Coffee Succ.} & \textbf{Coffee Ret.} \\
\midrule
\textbf{Frozen FiLM} & \textbf{53.0\%} & \textbf{725.7} & \textbf{99.9\%} & \textbf{544.1} \\
\textbf{Periodic FiLM} & 48.6\% & 707.0 & \textbf{99.9\%} & 527.6 \\
\textbf{Full-Wt Linear Hyper} & 43.7\% & 674.0 & 99.8\% & 526.1 \\
Folded Concat & 38.0\% & 648.2 & 99.9\% & 541.0 \\
RAD ($11.5$--$13.0\times$ slower) & 37.7\% & 619.7 & 96.4\% & 423.7 \\
Matched / Stream.\ DPT & 32.3\% / 32.1\% & 623.9 / 619.7 & 99.9\% / 99.8\% & 522.3 / 520.6 \\
MT-BC / Action-AD & 23.7\% / 22.3\% & 560.7 / 509.5 & 99.8\% / 84.2\% & 475.8 / 233.0 \\
\bottomrule
\end{tabular}}
\end{center}
\vskip -0.15in
\end{table}

\paragraph{Disentangling Supervision Target and Parameterization.}
Two controlled comparisons clarify where these gains originate.
First, in a strictly matched $2\times 2$ Objective $\times$ Prediction-Space factorial sharing the identical encoder, prefixes, and training steps (\cref{fig:decoupling_factorial}, right), Weight-Space FiLM beats Action-Space prediction under \emph{both} \textbf{AD-History} supervision ($-93.5$ vs.\ $-107.1$ PointMass; $-836.1$ vs.\ $-1031.2$ Dynamics) and \textbf{DPT-Endpoint} supervision ($-182.8$ vs.\ $-389.3$ PointMass, DiD $+192.8$; $-907.0$ vs.\ $-1384.6$ Dynamics, DiD $+282.4$), ruling out endpoint labels as the sole driver.
Second, holding the encoder and 4k refresh interval identical across generators (\cref{tab:main_sealed,tab:metaworld}), \textbf{Folded Concat} already secures the latency speedup via low-frequency context caching, yet multi-layer \textbf{FiLM} and \textbf{Full-Wt Hyper} add substantial return gains over Concat: on HC-Dynamics, Periodic FiLM improves over Concat by $+232.2$ (Bonferroni-significant); on Meta-World \texttt{Reach} at the matched 4k interval, Periodic FiLM adds $+10.6$\,pp and Full-Wt Hyper adds $+5.7$\,pp over Concat (with Frozen FiLM reaching $+15.0$\,pp). Full-Wt Hyper excels on HalfCheetah while FiLM excels on Meta-World and PointMass.
Thus, low-frequency generation drives the latency reduction, while the choice of multi-layer or full-weight parameterization governs how effectively the generated policy adapts across tasks.

\subsection{When Does a Generated Policy Need Fresh Experience?}
\label{sec:exp_refresh}

\cref{tab:main_sealed} surfaces a striking puzzle: \textbf{Frozen FiLM}---generating a single policy after 4k probe steps and never consulting the Transformer again---achieves the highest mean return on both HC-Dynamics ($-791.9$) and Dense PointMass ($-69.7$).
Does an agent ever need to refresh its generated weights?

\begin{figure*}[t]
\vskip 0.04in
\begin{center}
\begin{minipage}[c]{0.54\textwidth}
  \centering
  \includegraphics[width=\textwidth]{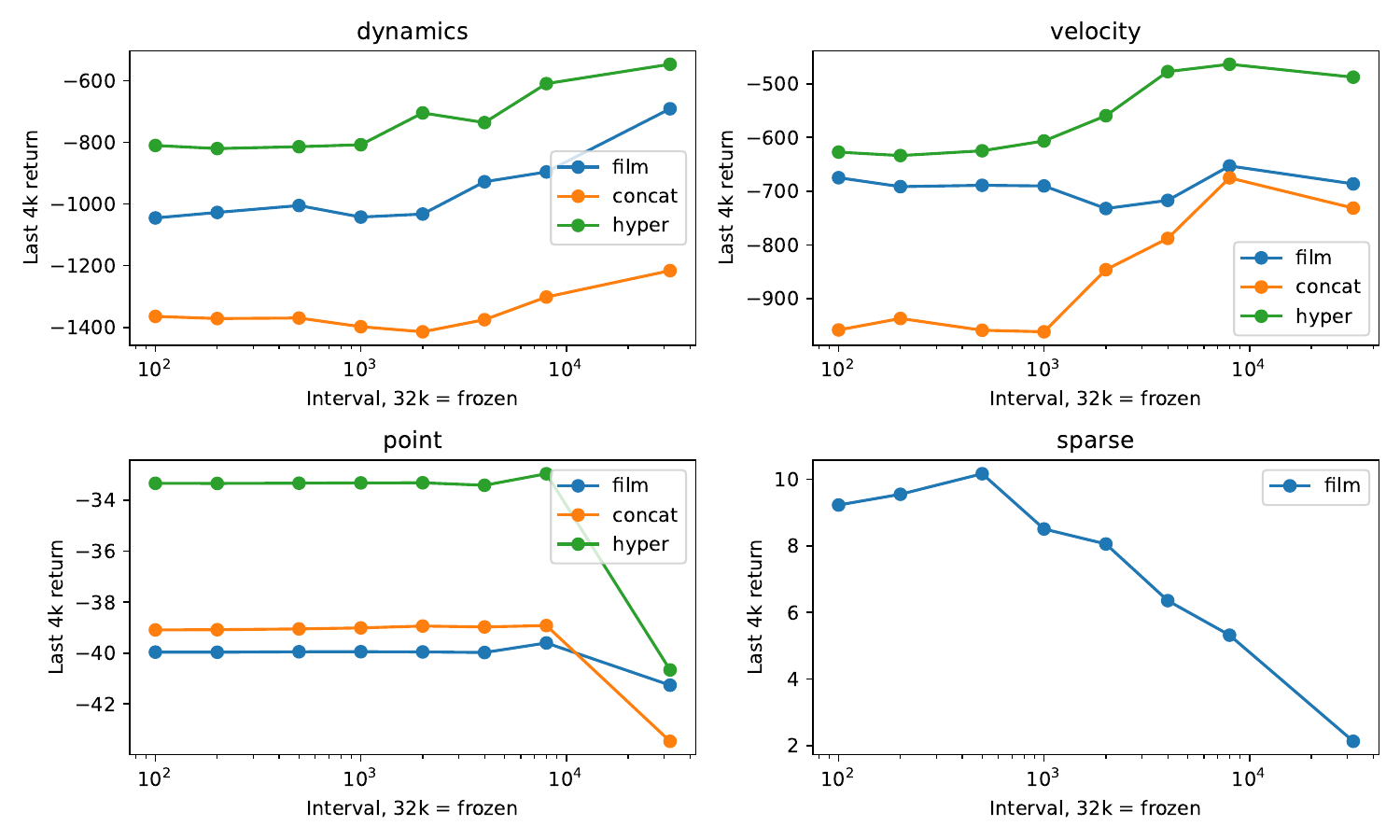}
\end{minipage}\hfill
\begin{minipage}[c]{0.44\textwidth}
  \centering
  \includegraphics[width=\textwidth]{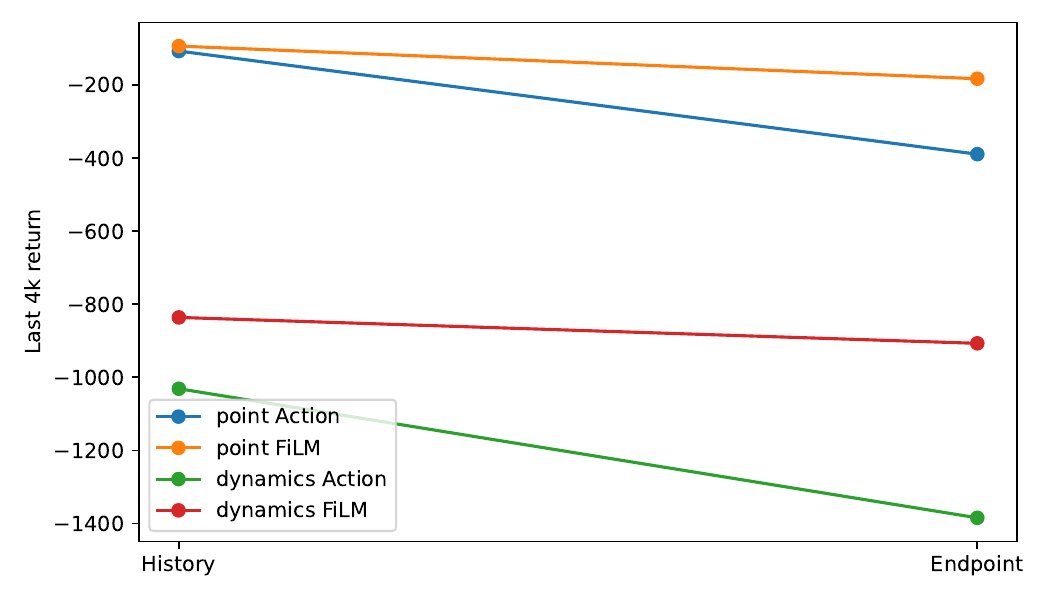}
\end{minipage}
\caption{\textbf{Regime-dependent refresh trade-off ($M$-sweep) and $2\times 2$ objective factorial.} \emph{Left:} Refresh intervals $M \in \{100, \dots, 32000=\text{frozen}\}$ on development tasks (3 seeds, 32k budget; distinct task split from \cref{tab:main_sealed}). Stationary HalfCheetah suites improve at large $M$, Dense PointMass dips slightly only at full freeze, whereas \textbf{Sparse Exploration reverses sharply}, requiring frequent refreshes ($M=200$--$500$) while Folded Concat collapses across every $M$ ($0.37$--$1.01$). \emph{Right:} Controlled $2\times 2$ factorial showing Weight-Space FiLM beats Action-Space prediction under both AD-History and DPT-Endpoint supervision.}
\label{fig:decoupling_factorial}
\end{center}
\vskip -0.15in
\end{figure*}

\paragraph{Refresh-Period Sweep Across Regimes.}
To test our behavioral hypothesis directly, we sweep $M \in \{100, 200, 500, 1000, 2000, 4000, 8000, 32000=\text{frozen}\}$ across all \textbf{104 regime$\times$model$\times M$ cells} spanning HC-Dynamics, HC-Velocity, Dense PointMass, Sparse (KL), and Sparse (NLL) on development tasks (3 seeds, 32k budget; \cref{fig:decoupling_factorial} left, representative checkpoints in \cref{app:msweep}, noting these dev-split means differ from the 45-task sealed test splits in \cref{tab:main_sealed}).
Compute strictly obeys the amortization model \cref{eq:cost_law} within \textbf{$<0.003$\,ms} (max error $0.0026$\,ms) across all 104 cells (e.g., Dynamics FiLM: $M=100$ measures $0.2689$\,ms vs.\ $0.2702$\,ms predicted; frozen $0.0474$\,ms, implying a single synchronous generation pause of $C_{\text{gen}} \approx 22.2$\,ms).
By contrast, \textbf{closed-loop return exhibits a sharp, regime-dependent reversal}:
\begin{itemize}
    \item \textbf{Stationary dense control:} On HC-Dynamics and HC-Velocity, early probing already identifies the task, so larger $M$ improves both speed and return (Dynamics Hyper $-809.9 \to -546.2$, FiLM $-1045.1 \to -690.7$; Velocity Hyper $-627.2 \to -463.7$ at $M=8000$). Dense PointMass stays flat from $M=100$ to $8000$ and dips mildly only under full freeze.
    \item \textbf{Sparse-reward exploration:} On Sparse PointMass (hidden goal, zero reward outside target radius), the trend inverts completely: freezing after initial probing fails (NLL Hyper $2.56$, FiLM $3.03$), whereas frequent weight refreshes ($M=200$) climb to \textbf{$25.32$} (Hyper) and \textbf{$10.66$} (FiLM). Crucially, shallow \textbf{Folded Concat collapses at every $M$} ($0.37$--$1.01$), suggesting that first-layer bias conditioning alone was insufficient for multi-round explore-then-exploit policy switching.
\end{itemize}

\begin{table}[t]
\caption{\textbf{Reward-only causal swap interventions.} Holding states and actions strictly identical and swapping only rewards $r_t$ from another task verifies reward internalization in generated weights (paired 95\% CIs).}
\label{tab:causality}
\vskip 0.06in
\begin{center}
\resizebox{\columnwidth}{!}{%
\begin{tabular}{lcc}
\toprule
\textbf{Suite \& Intervention} & \textbf{Matched $\to$ Swapped} & \textbf{Causal Drop [95\% CI]} \\
\midrule
HC-Velocity (Round-2 swap) & $-712.6 \to -882.2$ & $\mathbf{-169.5}$ [$-389, -26$] \\
HC-Dynamics (Round-2 swap) & $-867.6 \to -1192.6$ & $\mathbf{-325.1}$ [$-571, -156$] \\
Sparse PointMass (KL, Round-2) & $9.63 \to 0.53$ & $\mathbf{-9.09}$ [$-13.19, -5.50$] \\
Sparse PointMass (NLL, Round-2) & $10.20 \to 1.60$ & $\mathbf{-8.60}$ [$-13.34, -4.48$] \\
\textbf{Meta-World Reach-v3} & \textbf{47.6\% $\to$ 16.6\%} & $\mathbf{-31.0\,\text{pp}}$ [$-41.8, -20.3$] \\
Meta-World Coffee-Btn \emph{(ctrl)} & $99.7\% \to 99.7\%$ & $0.0$\,pp (state-observable) \\
\bottomrule
\end{tabular}}
\end{center}
\vskip -0.15in
\end{table}

\paragraph{Causal Reward Reliance and Failure Boundaries.}
To verify that generated weights genuinely internalize reward feedback rather than merely matching state transitions, \cref{tab:causality} holds $(s_t, a_t)$ strictly identical and replaces \emph{only} rewards $r_t$ with those from a different task.
Reward-only swaps cause large, statistically significant drops across all four evaluated continuous-control variants (HC-Velocity, HC-Dynamics, Sparse KL, and Sparse NLL; matching the entire first two rounds identically before swapping rewards) and a \textbf{$-31.0$\,pp} drop on hidden-goal Meta-World \texttt{reach-v3} (while state-observable \texttt{coffee-button-v3} acts as a $0.0$\,pp negative control).
Equally important, three targeted boundary audits confirm exactly where stateless weight generation stops working:
(1) short-horizon discrete \textbf{Dark Room} ($L=20$, clean Discrete SAC; \cref{app:darkroom}), where step-level Action-AD leads ($7.23$ vs.\ $1.88$ FiLM);
(2) zero-shot long-horizon Meta-World \textbf{\texttt{reach-v3} ($L=500$, \cref{app:full_sealed})}, where recurrent RAD ($50.5\%/49.8\%$) outperforms stateless FiLM ($34.4\%/32.5\%$); and
(3) \textbf{non-stationary abrupt velocity reversals} (\cref{app:nonstationary}), where resetting context recovers nearly $100\%$ ($0$--$1/23$ unrecovered) and delayed rewards/physics-only shifts strongly favor correct feedback ($+575$ to $+1183$), but unreset sliding windows suffer self-generated OOD trajectory drift.

\subsection{Can Offline Model Selection Reverse the Paradigm Comparison?}
\label{sec:exp_misalignment}

Would we reach the same conclusions about weight-space policy generation if we selected every checkpoint by standard held-out Gaussian validation NLL?
\cref{tab:misalignment} reveals an unexpected answer: \textbf{on HalfCheetah, offline NLL selection reverses not only rankings among weight generators, but even the head-to-head winner between a full-weight generator and Action-DPT.}
On HC-Velocity under \texttt{Offline-Best} (minimum validation NLL), Matched Action-DPT beats Full-Wt Linear Hyper ($-2109.1$ vs.\ $-2242.1$, a $-133.0$ deficit for Hyper), and Periodic FiLM beats Hyper by $+422.7$.
Under \texttt{Fixed-Last}, both rankings flip completely: Full-Wt Hyper surges by \textbf{$+1{,}398.1$} to $-843.9$, overtaking Matched DPT by \textbf{$+1{,}089.3$} and FiLM by $+233.1$.
HC-Dynamics exhibits the same reversal: Hyper moves from $-5.9$ behind DPT under \texttt{Offline-Best} to $+684.6$ ahead under \texttt{Fixed-Last}.

\begin{table*}[t]
\caption{\textbf{Offline Likelihood--Control Misalignment across architectures.} Switching from \texttt{Offline-Best} (min validation NLL) to \texttt{Fixed-Last} yields dramatic gains on HalfCheetah and Meta-World \texttt{Reach} for weight generators---reversing the mean ranking between Full-Wt Hyper and Matched DPT---whereas Dense PointMass shows slight preference for \texttt{Offline-Best}. Right column: HC-Velocity $2\times 2$ Mean$\times$Std cross-swap interaction ($\mathrm{LL}-\mathrm{EL}-\mathrm{LE}+\mathrm{EE}$).}
\label{tab:misalignment}
\vskip 0.06in
\begin{center}
\resizebox{\textwidth}{!}{%
\begin{tabular}{lccccc}
\toprule
\textbf{Architecture} & \textbf{HC-Dynamics} ($\text{Best}\to\text{Last}$, $\Delta$ [95\% CI]) & \textbf{HC-Velocity} ($\text{Best}\to\text{Last}$, $\Delta$ [95\% CI]) & \textbf{PointMass} ($\text{Best}\to\text{Last}$) & \textbf{MW Reach} ($\text{Best}\to\text{Last}$) & \textbf{Vel $\mu\times\sigma$} \\
\midrule
\textbf{Full-Wt Linear Hyper} & $-1446.7 \to -833.3$ ($\mathbf{+613.4}$ [$+371, +888$]) & $-2242.1 \to -843.9$ ($\mathbf{+1398.1}$ [$+967, +1800$]) & $-103.3 \to -112.8$ & $38.1\% \to 43.7\%$ & $\mathbf{+573.4}$ \\
\textbf{Periodic FiLM} & $-1252.8 \to -944.7$ ($\mathbf{+308.1}$ [$+151, +490$]) & $-1819.4 \to -1077.1$ ($\mathbf{+742.3}$ [$+528, +977$]) & $-78.8 \to -86.9$ & $30.0\% \to 48.6\%$ & $+179.9$ \\
\textbf{Frozen FiLM} & $-1190.6 \to -791.9$ ($\mathbf{+398.7}$ [$+229, +570$]) & $-1838.1 \to -1153.3$ ($\mathbf{+684.8}$ [$+426, +1002$]) & $-70.8 \to -69.7$ & $37.5\% \to 53.0\%$ & --- \\
Folded Concat & $-1324.9 \to -1177.0$ ($+147.9$ [$+27, +288$]) & $-1658.6 \to -1248.1$ ($+410.5$ [$+88, +689$]) & $-94.4 \to -112.4$ & $33.5\% \to 38.0\%$ & $+272.0$ \\
\midrule
Matched Action-DPT & $-1440.8 \to -1517.9$ ($-77.2$, spans 0) & $-2109.1 \to -1933.2$ ($+175.8$, spans 0) & $-291.7 \to -345.4$ & $20.2\% \to 32.3\%$ & $-83.5$ \\
RAD / Action-AD & $-1652\to -1635$ / $-1537\to -1576$ (span 0) & $-2348\to -2268$ / $-2194\to -2226$ (span 0) & $-788\to -783$ / $-945\to -995$ & $32.1\to 37.7\%$ / $18.6\to 22.3\%$ & --- \\
\bottomrule
\end{tabular}}
\end{center}
\vskip -0.15in
\end{table*}

\begin{figure*}[t]
\vskip 0.04in
\begin{center}
\begin{minipage}[c]{0.53\textwidth}
  \centering
  \includegraphics[width=\textwidth]{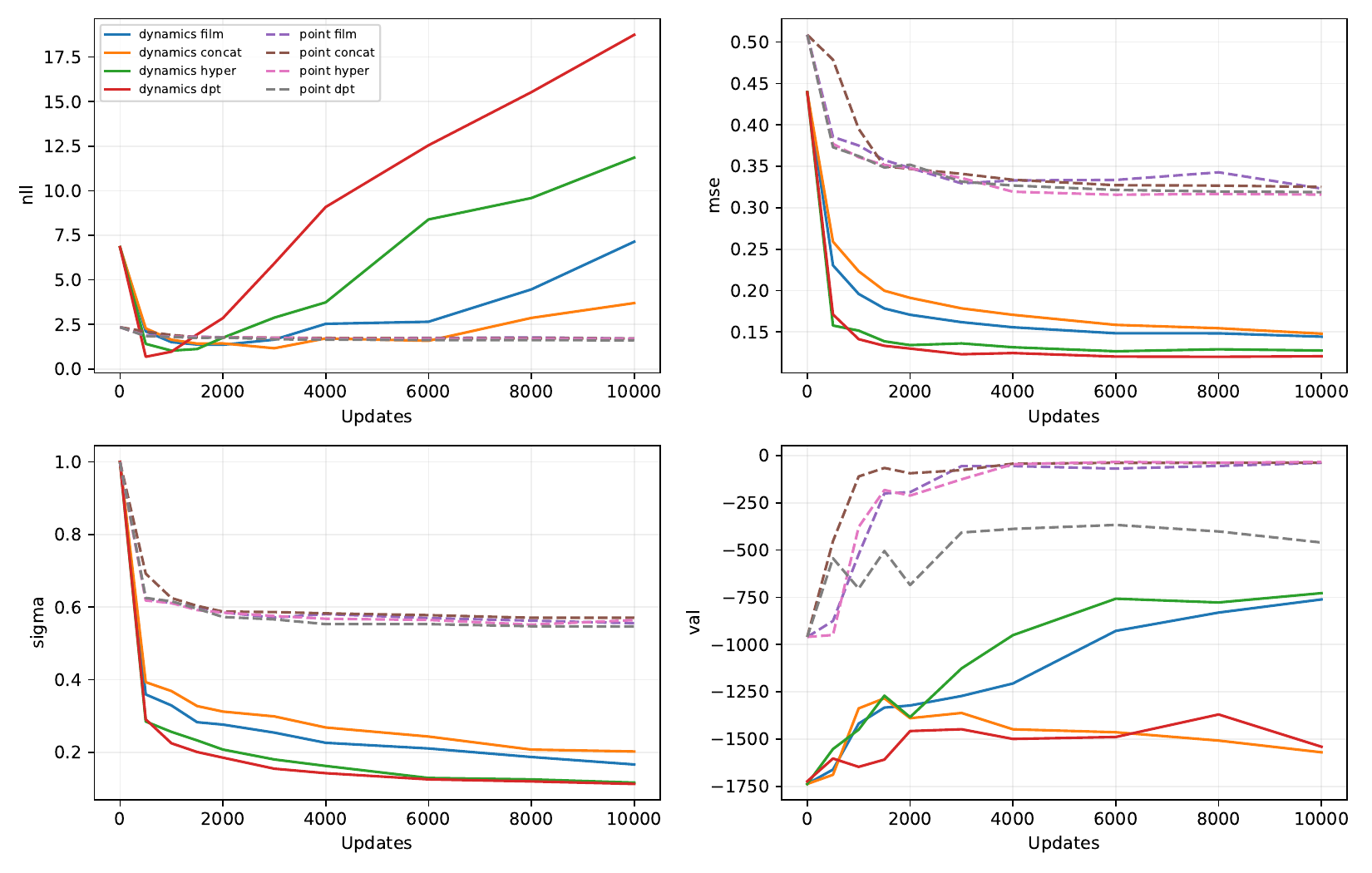}
\end{minipage}\hfill
\begin{minipage}[c]{0.45\textwidth}
  \centering
  \includegraphics[width=\textwidth]{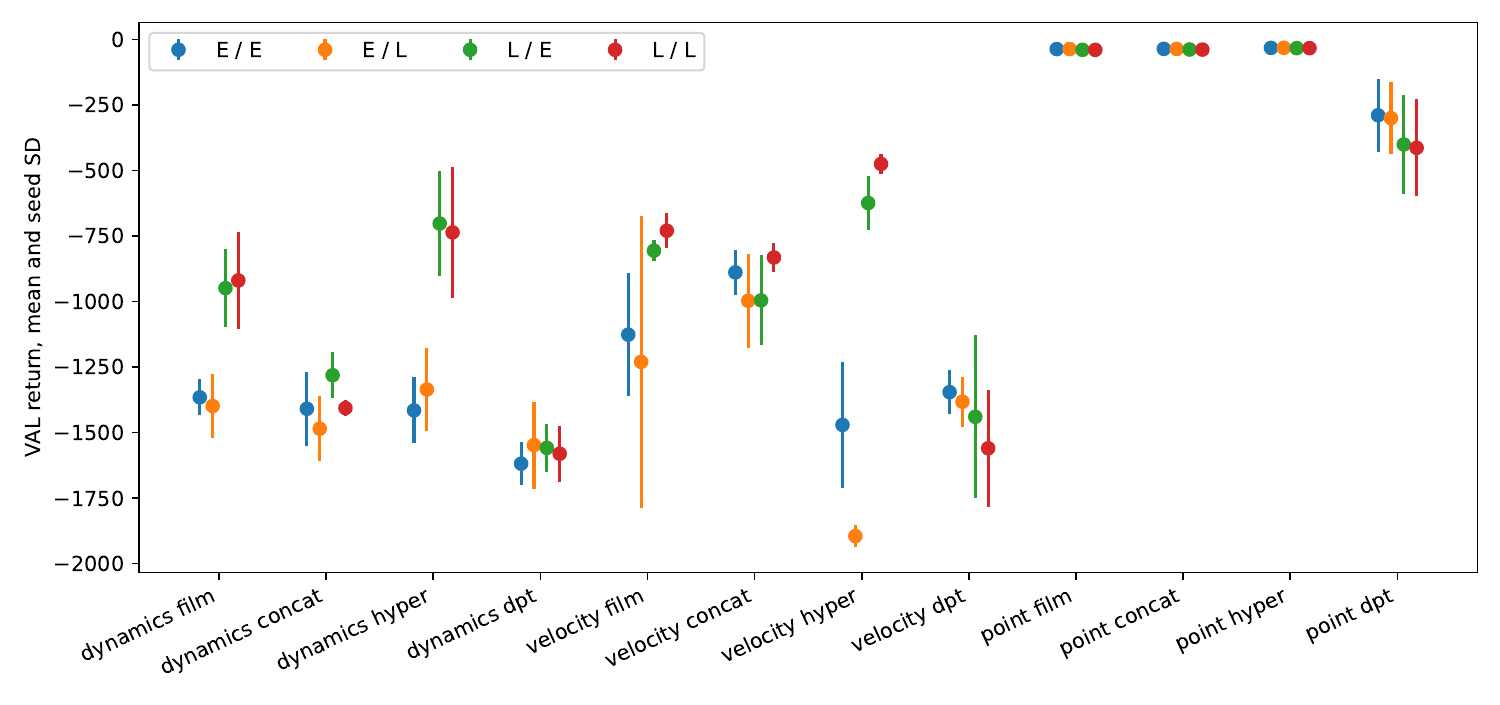}
\end{minipage}
\caption{\textbf{Mechanism of Offline Likelihood--Control Misalignment.} \emph{Left:} On HC-Dynamics, held-out Gaussian NLL correlates \emph{positively} with closed-loop return (Hyper Spearman $\rho = +0.52$ to $+0.73$, NLL regret $704$--$823$; FiLM $\rho = +0.14$ to $+0.19$, regret $381$--$640$), while validation \textbf{Action-MSE} tracks control strongly ($\rho = -0.67$ to $-0.99$, zero regret on $2/3$ seeds). \emph{Right:} $2\times 2$ Mean ($\mu$) $\times$ Std ($\sigma$) cross-swap between Early (E) and Late (L) checkpoints: sharper $\sigma$ hurts early means (Hyper $\mathrm{EE}\,-1471 \to \mathrm{EL}\,-1895$) but improves accurate late means ($\mathrm{LE}\,-624 \to \mathrm{LL}\,-475$, interaction $+573.4$).}
\label{fig:misalignment}
\end{center}
\vskip -0.15in
\end{figure*}

\paragraph{Mechanism and Scope.}
\cref{fig:misalignment} isolates the cause: during late training, weight generators simultaneously refine their predicted action mean $\mu_\theta(s)$ and shrink $\sigma_\theta$.
Under multi-seed expert gait heterogeneity, smaller $\sigma_\theta$ inflates Gaussian residual penalties $(a-\mu_\theta)^2/(2\sigma_\theta^2)$ on validation transitions---driving NLL sharply upward even as validation Action-MSE falls monotonically and closed-loop return improves.
Swapping Early (\texttt{E}) and Late (\texttt{L}) mean and std heads confirms a strong positive interaction on HC-Velocity (Hyper $+573.4$, Concat $+272.0$, FiLM $+179.9$ vs.\ DPT $-83.5$).
Crucially, \cref{tab:misalignment} also delineates the boundary of this finding: on simpler Dense PointMass, \texttt{Offline-Best} slightly outperforms \texttt{Fixed-Last} ($-78.8$ vs.\ $-86.9$ for FiLM).
The methodological lesson is therefore precise: \emph{validation likelihood can systematically misrank policy generators in complex continuous control}; fair ICRL evaluation should never rely on NLL early stopping alone, but instead pair symmetric protocols (\texttt{Fixed-Last}, \texttt{Online-VAL}, \texttt{Offline-Best}) with validation Action-MSE.

\subsection{What New Capabilities Do Executable Policies Unlock?}
\label{sec:exp_continuation}

Because Weight-Space ICRL produces an unmodified PyTorch MLP actor rather than implicit Transformer activations, it establishes a direct bridge from gradient-free in-context adaptation to gradient-based online improvement:
$\text{Offline Meta-Training} \to \text{In-Context Policy Generation} \to \text{Online RL}$.

\begin{figure*}[t]
\vskip 0.04in
\begin{center}
\centerline{\includegraphics[width=0.96\textwidth]{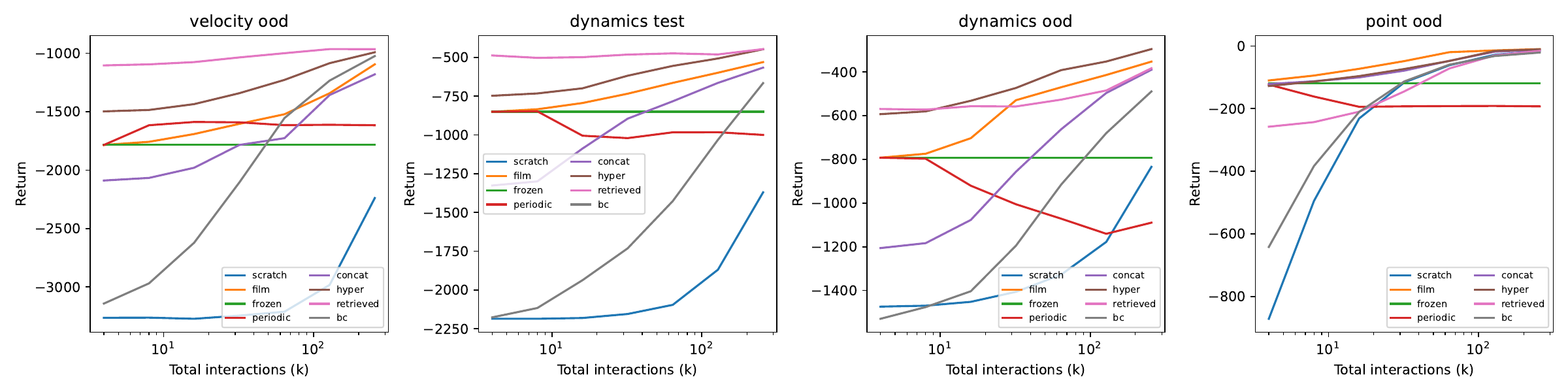}}
\caption{\textbf{Seamless online PPO continuation across 4 suites $\times$ 8 arms ($4\text{k} \to 256\text{k}$ total interactions, 3 seeds).} Handing 4k-generated native 5.7K-param MLPs directly to unmodified SB3 PPO shows no substantial early performance degradation, surpasses privileged library retrieval on Dynamics OOD, and beats 1,500-step post-hoc DPT distillation on all 4 suites.}
\label{fig:ppo_cont}
\end{center}
\vskip -0.15in
\end{figure*}

\begin{table*}[t]
\caption{\textbf{256k unmodified online PPO continuation} (4k probe + 252k stock SB3 PPO, 3 seeds). Weight-Space warm starts need zero extra distillation, beat scratch PPO and 1,500-step offline KL distillation of DPT on all 4 suites, and beat privileged bank retrieval on Dynamics OOD.}
\label{tab:ppo_cont}
\vskip 0.06in
\begin{center}
\resizebox{\textwidth}{!}{%
\begin{tabular}{lccccc}
\toprule
\textbf{Continuation Arm (4k Probe + 252k Stock PPO)} & \textbf{HC-Dyn TEST} & \textbf{HC-Dyn OOD} & \textbf{HC-Vel OOD} & \textbf{Point OOD} & \textbf{Extra Distill Cost} \\
\midrule
\textbf{Full-Wt Linear Hyper $\to$ Stock PPO (Ours)} & $\mathbf{-446.9}$ & $\mathbf{-295.5}$ & $\mathbf{-991.8}$ & $-10.6$ & \textbf{0 grad steps (0 ms)} \\
\textbf{Foldable FiLM $\to$ Stock PPO (Ours)} & $-529.7$ & $-352.8$ & $-1094.9$ & $\mathbf{-9.9}$ & \textbf{0 grad steps (0 ms)} \\
DPT + 1,500-Step Offline KL Distill $\to$ Stock PPO & $-799.3$ & $-512.9$ & $-1170.8$ & $-11.0$ & 1,500 grad steps (+1.6--2.6 s) \\
Privileged Training-Bank Retrieved $\to$ Stock PPO & $-445.8$ & $-383.2$ & $-965.3$ & $-15.6$ & Requires Oracle Bank \\
Scratch PPO (matched 256k total budget) & $-1370.0$ & $-834.3$ & $-2239.2$ & $-16.1$ & 0 \\
\bottomrule
\end{tabular}}
\end{center}
\vskip -0.15in
\end{table*}

Handing 4k-generated native MLPs directly to unmodified Stable-Baselines3 PPO (fresh critics, fresh optimizers, fresh reward normalization; \cref{fig:ppo_cont,tab:ppo_cont}):
(1) exhibits \textbf{no substantial early performance degradation} while achieving far higher asymptotic mastery---on Dynamics OOD, \textbf{Full-Wt Hyper + PPO ($-295.5$)} and \textbf{FiLM + PPO ($-352.8$)} reach 90\% of teacher improvement on \textbf{$19/24$} and \textbf{$15/24$} task-seed runs versus \textbf{$0/24$} for scratch PPO, even surpassing privileged training-bank \texttt{Retrieved + PPO} ($-383.2$);
(2) reaches 50\% teacher improvement immediately upon initialization ($4\text{k}$ vs.\ $256\text{k}$ evaluation horizon, a $64\times$ median sample-efficiency ratio on paired HalfCheetah runs, bounded by the probe and maximum budget; \cref{app:ppo_thresholds}); and
(3) \textbf{beats DPT post-hoc distillation + PPO on all 4/4 suites}, even when DPT receives 1,500 extra offline KL gradient updates ($+1.6$--$2.6$\,s/task) to distill its fixed-context behavior into an MLP before running PPO.
Additional ablations in \cref{app:synthesis,app:recipe,app:sac} verify zero-bank compositional synthesis relative to unaligned linear weight interpolation, Continuous SAC source-algorithm transfer over Action-AD, and graceful degradation under truncated suboptimal sources.

\section{Related Work}
\label{sec:related}

\paragraph{Supervised and RL-Based In-Context RL.}
In-context RL \citep{moeini2025survey} divides broadly into \emph{RL-based ICRL}, which trains sequence models with explicit value functions or Q-learning objectives \citep{grigsby2024amago,tarasov2025qlearning,xu2026icql}, and \emph{supervised offline ICRL}, which trains causal sequence models purely from logged histories without critics \citep{laskin2023algorithm,lee2023dpt,ma2026rad}.
Although DPT \citep{lee2023dpt} permits updating its stored context only at episode boundaries during online rollouts, AD, DPT, and RAD all invoke the sequence model at \emph{every control step} to predict in action space.
We instead investigate the complementary \emph{weight-space} output interface under matched supervised, critic-free, trajectory-only constraints, isolating both compute amortization and refresh-frequency dynamics.

\paragraph{Meta-RL and Hypernetworks for Control.}
Mapping task context to policy weights builds directly on hypernetworks \citep{ha2017hypernetworks}, FiLM \citep{perez2018film}, and probabilistic context meta-RL \citep{duan2016rl2,rakelly2019pearl}.
Two works are particularly close: \citet{beck2023hypernetworks,beck2023recurrent} showed that properly initialized recurrent hypernetworks mapping interaction experience to policy weights are strong in \emph{RL-trained} meta-RL, and \textbf{HyperDistill} \citep{xiong2024hyperdistill} distilled morphology-conditioned hypernetworks into fast standalone MLPs.
Related efforts include dynamics-conditioned hypernetworks \citep{beukman2023dynamics,benad2026dmash}, Hyper-Decision Transformer adapters \citep{xu2023hdt}, offline actor-critic hypernetwork meta-RL \citep{li2024r2pgo}, and amortized low-rank model adaptation \citep{palafox2026claw}.
Unlike RL-trained meta-RL (which relies on critics and online/value-based meta-training) and HyperDistill (which conditions on privileged morphology descriptors rather than active reward-bearing experience), we study \emph{purely supervised, trajectory-only offline ICRL} over active interaction experience $(s,a,r)$, unify Folded Concat, FiLM, and Full-Weight Linear Hypernetworks, and expose the resulting refresh-frequency trade-off, Offline Likelihood--Control Misalignment, and online PPO continuation.

\paragraph{Weight-Space Learning and Weight-Space Programming.}
A rapidly growing line of work models or generates neural parameters directly: checkpoint diffusion \citep{peebles2022learning}, weight autoencoders \citep{schurholt2024sane}, weight foundation models \citep{weightspacelabs2026theta}, and RL weight trajectory modeling \citep{tang2025tipl}.
Concurrently, \emph{weight-space programming} converts external information directly into weights at inference time---mapping text or documents to LLM LoRA adapters in Text-to-LoRA \citep{charakorn2025texttolora} and Doc-to-LoRA \citep{charakorn2026doctolora}, language instructions to visuomotor policies in DISC \citep{ren2026disc}, language plus demonstration videos to VLA LoRAs in WIZARD \citep{bianchi2026wizard}, and formal specifications to verifiable policy weights \citep{gross2026wsp}.
Weight-Space ICRL extends this wave from static text, instructions, or passive demonstrations to \emph{closed-loop interaction experience with reward feedback} ($\mathcal{H}_k \to \theta_k \to \pi_{\theta_k} \to \mathcal{H}_{k+1}$), where generated weights actively shape future observations, exploration, and credit assignment.

\section{Limitations and Conclusion}
\label{sec:discussion}

\paragraph{Limitations and Future Directions.}
Consistent with our temporal decoupling hypothesis, four clear boundaries govern Weight-Space ICRL:
(1) \textbf{Intra-episode memory:} stateless generated MLPs underperform step-level sequence models when decisions require rapid within-episode belief tracking (Discrete SAC Dark Room and zero-shot $L=500$ Meta-World \texttt{reach-v3}); generating lightweight recurrent actors (e.g., GRU-MLPs) is a natural next step.
(2) \textbf{Fixed refresh intervals and abrupt shifts:} our study uses fixed intervals $M$, and unreset sliding windows suffer OOD trajectory drift under abrupt velocity sign reversals (\cref{app:nonstationary}); learning an adaptive refresh trigger or shift-conditioned context reset directly connects our compute model with non-stationary control.
(3) \textbf{Endpoint synthesis plateau:} endpoint behavioral supervision rapidly reaches an offline plateau rather than improving monotonically forever, making our native-MLP online PPO handoff (\cref{sec:exp_continuation}) the natural mechanism to exceed offline ceilings.
(4) \textbf{Unimodal action averaging:} Gaussian Action-NLL averages distinct multi-seed expert gaits when early context cannot disambiguate teacher seed; multimodal policy generators (e.g., flow or diffusion heads) may narrow the residual gap to oracle teachers.
Finally, while our benchmarks use simulated continuous control and robotic manipulation, decoupling slow multimodal experience encoders from fast local neural controllers offers a natural blueprint for future embodied robotics.

\paragraph{Conclusion.}
We revisited a foundational design choice in supervised in-context reinforcement learning: \emph{should a context model output the next action, or an executable policy in weight space?}
Our results show that action supervision does not require action-space inference, and generating weights does not require supervising weights.
Across 135 sealed continuous-control tasks and Meta-World ML1, Weight-Space ICRL improves both closed-loop return and serial control speed ($47\times$--$60\times$ faster than matched DPT; $32\times$--$38\times$ faster than RAD), reveals regime-dependent refresh dynamics between stationary control and sparse exploration, exposes how offline likelihood selection can reverse paradigm comparisons, and exports standalone native policies that accelerate downstream online PPO without further distillation.

\section*{Impact Statement}
This paper investigates algorithmic efficiency and policy generation in offline in-context reinforcement learning. Decoupling expensive contextual inference from lightweight control substantially lowers inference latency for continuous control. No human-subject data or high-risk deployment systems are introduced, and we foresee no negative societal impacts beyond general considerations for autonomous control.

\bibliography{references}
\bibliographystyle{icml2025}

\newpage
\appendix
\onecolumn
\section{Algorithm Pseudocode}
\label{app:algorithm}

\cref{alg:ws_icrl} summarizes the offline pure-trajectory meta-training loop and dual-timescale test-time execution of Weight-Space In-Context Reinforcement Learning.

\begin{algorithm}[h]
\caption{Weight-Space In-Context Reinforcement Learning (Training \& Deployment)}
\label{alg:ws_icrl}
\begin{algorithmic}[1]
\STATE {\bfseries Phase I: Offline Meta-Training} (no critic, no teacher checkpoints)
\STATE Initialize hierarchical encoder $E_\psi$, weight generator $G_\phi$, and shared base $\theta_{\text{base}}$.
\FOR{training step $= 1, \dots, N_{\text{steps}}$}
    \STATE Sample training task $\mathcal{T}$, interaction history $\mathcal{H}_k$, and target batch $(s,a)\sim\mathcal{D}_{\text{tgt}}$.
    \STATE Encode experience $c_k = E_\psi(\mathcal{H}_k) \in \mathbb{R}^{128}$.
    \STATE Generate native MLP weights $\theta_k = G_\phi(c_k; \theta_{\text{base}})$ (Folded Concat, Foldable FiLM, or Full-Wt Linear Hyper).
    \STATE Update $(\psi,\phi,\theta_{\text{base}})$ end-to-end by minimizing $\mathcal{L} = -\log \pi_{\theta_k}(a\mid s)$ (\cref{eq:nll_loss}).
\ENDFOR
\STATE {\bfseries Phase II: Test-Time Execution on Unseen $\mathcal{T}_{\text{new}}$} (frozen $\psi,\phi,\theta_{\text{base}}$)
\STATE Probe $\mathcal{T}_{\text{new}}$ with base policy $\pi_{\theta_{\text{base}}}$ to gather initial experience $\mathcal{H}_0$.
\FOR{adaptation round $k = 1, 2, \dots$ (every $M$ control steps)}
    \STATE Generate standalone native weights once: $\theta_k \leftarrow G_\phi(E_\psi(\mathcal{H}_{k-1}); \theta_{\text{base}})$.
    \STATE Execute 5.7K-param MLP $a_t \sim \pi_{\theta_k}(s_t)$ independently for $M$ steps (zero Transformer queries); append $\tau_k$ to $\mathcal{H}_k$.
\ENDFOR
\STATE {\bfseries Optional Online Continuation:} Export $\theta_k$ directly into unmodified stock online PPO.
\end{algorithmic}
\end{algorithm}

\section{Complete Sealed Benchmark Protocols and Meta-World $L=500$ Boundary}
\label{app:full_sealed}

\paragraph{Symmetric Selection Protocols (\texttt{Online-VAL} and \texttt{Offline-Best}).}
\cref{tab:app_selection} complements \cref{tab:main_sealed} across all nine methods on the 135 sealed unseen continuous-control tasks (5 meta-seeds $\times$ 45 tasks per suite).
Under \texttt{Online-VAL} (best checkpoint on disjoint validation environments), Periodic FiLM matches \texttt{Fixed-Last} and beats Matched DPT, Streaming DPT, RAD, Action-AD, and MT-BC on every suite with Bonferroni simultaneous 95\% CIs excluding zero (Dynamics vs.\ DPT $+534.7$ $[+194.2, +978.5]$, vs.\ RAD $+674.9$ $[+418.8, +961.4]$; Velocity vs.\ DPT $+973.5$ $[+615.4, +1280.6]$, vs.\ RAD $+1244.2$ $[+821.6, +1653.9]$; PointMass vs.\ DPT $+206.6$ $[+42.4, +436.1]$).
Even under \texttt{Offline-Best} (minimum validation NLL), Periodic FiLM still exceeds every action-space baseline across all three suites with paired 95\% CIs strictly positive (Dynamics vs.\ DPT $+188.0$ $[+53.2, +346.5]$, vs.\ RAD $+399.3$ $[+276.6, +537.1]$; Velocity vs.\ DPT $+289.7$ $[+127.1, +457.4]$, vs.\ RAD $+528.4$ $[+214.4, +822.6]$; PointMass vs.\ DPT $+212.9$ $[+101.7, +353.2]$, vs.\ RAD $+709.1$ $[+614.6, +803.3]$).

\begin{table}[h]
\caption{Complete 5-seed $\times$ 45-task sealed continuous-control returns under \texttt{Online-VAL} and \texttt{Offline-Best} selection (last-4k mean $\pm$ seed SD across all 45 tasks).}
\label{tab:app_selection}
\vskip 0.06in
\begin{center}
\begin{small}
\begin{tabular}{lcccccc}
\toprule
 & \multicolumn{3}{c}{\textbf{\texttt{Online-VAL} Selection}} & \multicolumn{3}{c}{\textbf{\texttt{Offline-Best} (Min NLL) Selection}} \\
\cmidrule(lr){2-4}\cmidrule(lr){5-7}
\textbf{Method} & \textbf{HC-Dyn} & \textbf{HC-Vel} & \textbf{PointMass} & \textbf{HC-Dyn} & \textbf{HC-Vel} & \textbf{PointMass} \\
\midrule
Frozen FiLM & $\mathbf{-791.9 \pm 71}$ & $-1153.3 \pm 167$ & $\mathbf{-69.5 \pm 2.6}$ & $\mathbf{-1190.6 \pm 170}$ & $-1838.1 \pm 289$ & $\mathbf{-70.8 \pm 5.3}$ \\
Periodic FiLM & $-944.7 \pm 57$ & $-1077.1 \pm 155$ & $-85.2 \pm 28.9$ & $-1252.8 \pm 136$ & $-1819.4 \pm 165$ & $-78.8 \pm 29.2$ \\
Full-Wt Linear Hyper & $-833.3 \pm 82$ & $\mathbf{-983.2 \pm 333}$ & $-104.4 \pm 34.4$ & $-1446.7 \pm 82$ & $-2242.1 \pm 409$ & $-103.3 \pm 33.9$ \\
Folded Concat & $-1198.2 \pm 72$ & $-1343.0 \pm 238$ & $-94.4 \pm 23.1$ & $-1324.9 \pm 77$ & $\mathbf{-1658.6 \pm 181}$ & $-94.4 \pm 23.1$ \\
\midrule
Matched Action-DPT & $-1479.4 \pm 117$ & $-2050.6 \pm 98$ & $-291.7 \pm 125$ & $-1440.8 \pm 76$ & $-2109.1 \pm 52$ & $-291.7 \pm 125$ \\
Streaming Action-DPT & $-1488.0 \pm 63$ & $-2037.8 \pm 135$ & $-666.0 \pm 258$ & $-1443.4 \pm 61$ & $-2111.0 \pm 65$ & $-693.1 \pm 214$ \\
RAD & $-1619.7 \pm 37$ & $-2321.3 \pm 126$ & $-793.7 \pm 81$ & $-1652.2 \pm 85$ & $-2347.8 \pm 136$ & $-788.0 \pm 79$ \\
Action-AD & $-1566.1 \pm 48$ & $-2216.2 \pm 57$ & $-965.8 \pm 82$ & $-1537.3 \pm 47$ & $-2193.8 \pm 36$ & $-945.3 \pm 86$ \\
Multi-Task BC & $-1494.4 \pm 19$ & $-2348.6 \pm 34$ & $-863.7 \pm 10$ & $-1495.7 \pm 17$ & $-2342.0 \pm 35$ & $-862.8 \pm 15$ \\
\bottomrule
\end{tabular}
\end{small}
\end{center}
\vskip -0.1in
\end{table}

\paragraph{Meta-World ML1 Full 50/50 Split and Zero-Shot $L=500$ Transfer Boundary.}
On the original 50-train / 50-test Meta-World ML1 split (3 meta-seeds, $L=100$, 10k budget), FiLM achieves $99.9\%$ on \texttt{coffee-button-v3} (vs.\ $94.9\%$ RAD, $+4.96$\,pp, 95\% CI $[+2.88, +7.28]$; $83.6\%$ Action-AD) and $42.9\%$ on \texttt{reach-v3} (vs.\ $42.7\%$ RAD, $21.5\%$ Action-AD).
When transferring $L=100$-trained models zero-shot to $L=500$ episodes (10k / 20k budgets), all methods saturate \texttt{coffee-button-v3} ($100\% / 100\%$ FiLM vs.\ $99.7\% / 99.7\%$ RAD), whereas on \texttt{reach-v3} recurrent RAD ($50.5\% / 49.8\%$) outperforms stateless FiLM ($34.4\% / 32.5\%$; Action-AD $27.2\% / 26.1\%$), illustrating the intra-episode memory boundary in \cref{sec:discussion}.
Meta-World \texttt{push-v3} source PPO histories reached $82.3\%$ success, below our pre-specified $85\%$ source quality gate, and were halted prior to distillation.

\section{Real-Time 60-Second Wall-Clock Throughput}
\label{app:wallclock}

\begin{figure}[h]
\begin{center}
\includegraphics[width=0.90\textwidth]{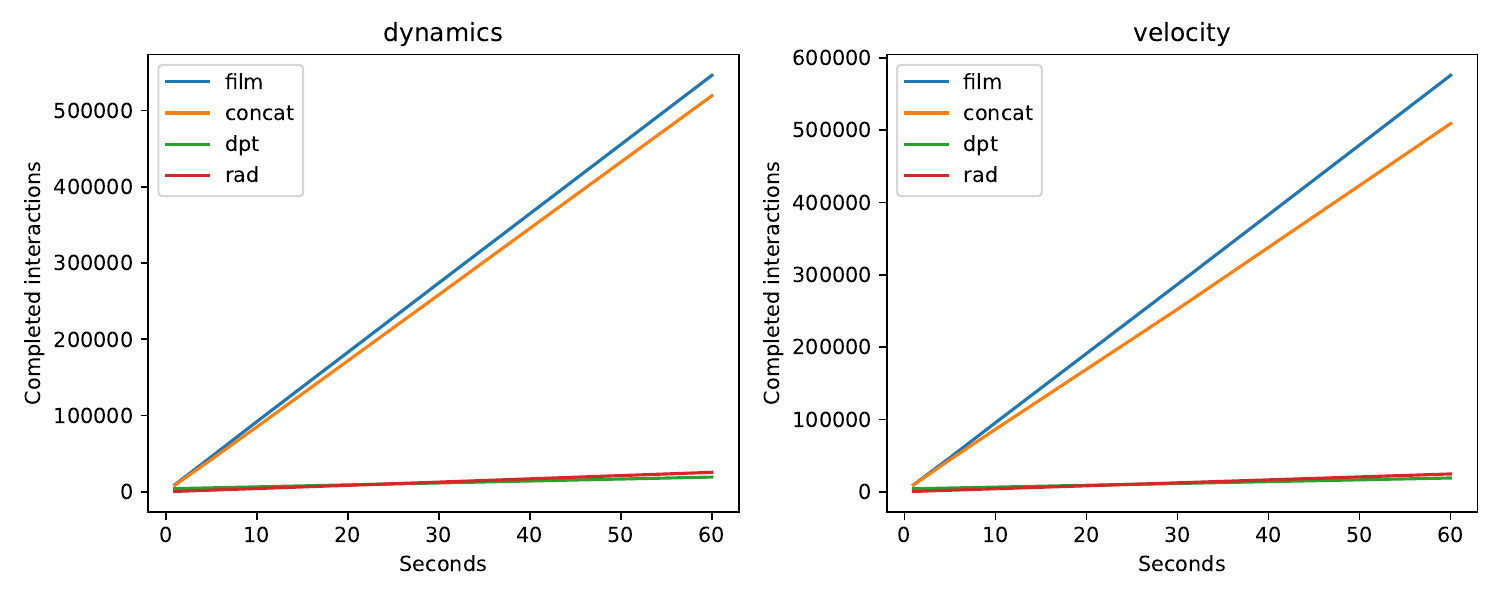}
\caption{\textbf{Real-time 60-second wall-clock throughput.} Weight-Space ICRL completes 510k--570k serial environment steps per minute versus $\sim$20k for Matched DPT and RAD ($>20\times$).}
\label{fig:app_wallclock}
\end{center}
\vskip -0.1in
\end{figure}

Under a fixed physical wall-clock budget of 60 seconds in serial execution (\cref{fig:app_wallclock}), Weight-Space models (FiLM and Folded Concat) complete \textbf{510k--570k} environment interactions on HalfCheetah-Dynamics and HalfCheetah-Velocity, compared to roughly \textbf{20k} interactions for Matched DPT and RAD ($>20\times$ real-time throughput).

\section{Refresh-Period $M$ Sweep and Horizon-Scaling Ablations}
\label{app:msweep}

\cref{tab:app_msweep} provides representative checkpoints from the 104-cell refresh-period sweep ($M \in \{100, 200, 500, 1000, 2000, 4000, 8000, 32000=\text{frozen}\}$ across HC-Dynamics, HC-Velocity, Dense PointMass, Sparse KL, and Sparse NLL; 3 meta-seeds, development splits, 32k budget) backing \cref{fig:decoupling_factorial}.
Across all 104 cells, measured batch-1 serial latency matches $C_{\text{policy}} + C_{\text{gen}}/M$ to within $<0.003$\,ms (max error $0.0026$\,ms), with a single synchronous generation pause of $C_{\text{gen}} \approx 22.2$\,ms on HalfCheetah.

\begin{table}[h]
\caption{Representative refresh-period $M$ checkpoints (dev splits, 3 meta-seeds, 32k budget) showing exact latency amortization across all 104 cells, regime reversal between stationary dense control and sparse exploration, and Folded Concat collapse on sparse exploration.}
\label{tab:app_msweep}
\vskip 0.06in
\begin{center}
\begin{small}
\begin{tabular}{lcccccc}
\toprule
\textbf{Regime / Model} & $M=100$ & $M=200$ & $M=1000$ & $M=4000$ & $M=32000$ (Freeze) & \textbf{Latency Fit} \\
\midrule
HC-Dynamics $\cdot$ FiLM & $-1045.1$ & $-1027.2$ & $-1042.2$ & $-927.6$ & $\mathbf{-690.7}$ & $<0.003$\,ms \\
HC-Dynamics $\cdot$ Full-Wt Hyper & $-809.9$ & $-819.9$ & $-807.5$ & $-735.6$ & $\mathbf{-546.2}$ & $<0.003$\,ms \\
HC-Dynamics $\cdot$ FiLM Latency (ms) & 0.2689 & 0.1578 & 0.0706 & 0.0534 & \textbf{0.0474} & Pred.\ 0.2702 / 0.0474 \\
\midrule
Sparse Explore (NLL) $\cdot$ Hyper & 24.34 & $\mathbf{25.32}$ & 23.96 & 21.29 & 2.56 & $<0.003$\,ms \\
Sparse Explore (NLL) $\cdot$ FiLM & 10.35 & $\mathbf{10.66}$ & 9.79 & 7.75 & 3.03 & $<0.003$\,ms \\
Sparse Explore (NLL) $\cdot$ Folded Concat & 0.37 & 0.45 & 0.66 & 0.97 & 0.81 & Peak 1.01 ($M=8000$) \\
\bottomrule
\end{tabular}
\end{small}
\end{center}
\vskip -0.1in
\end{table}

\begin{figure}[h]
\begin{center}
\begin{minipage}[c]{0.49\textwidth}
  \centering
  \includegraphics[width=\textwidth]{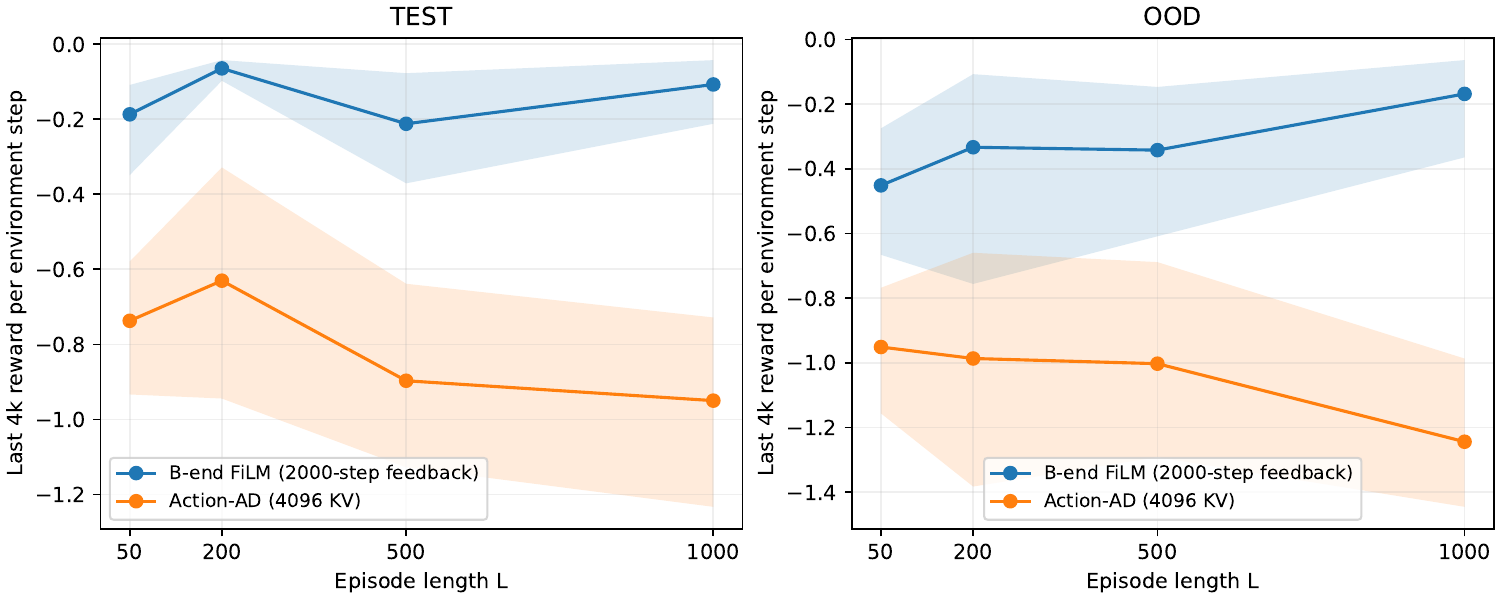}
\end{minipage}\hfill
\begin{minipage}[c]{0.49\textwidth}
  \centering
  \includegraphics[width=\textwidth]{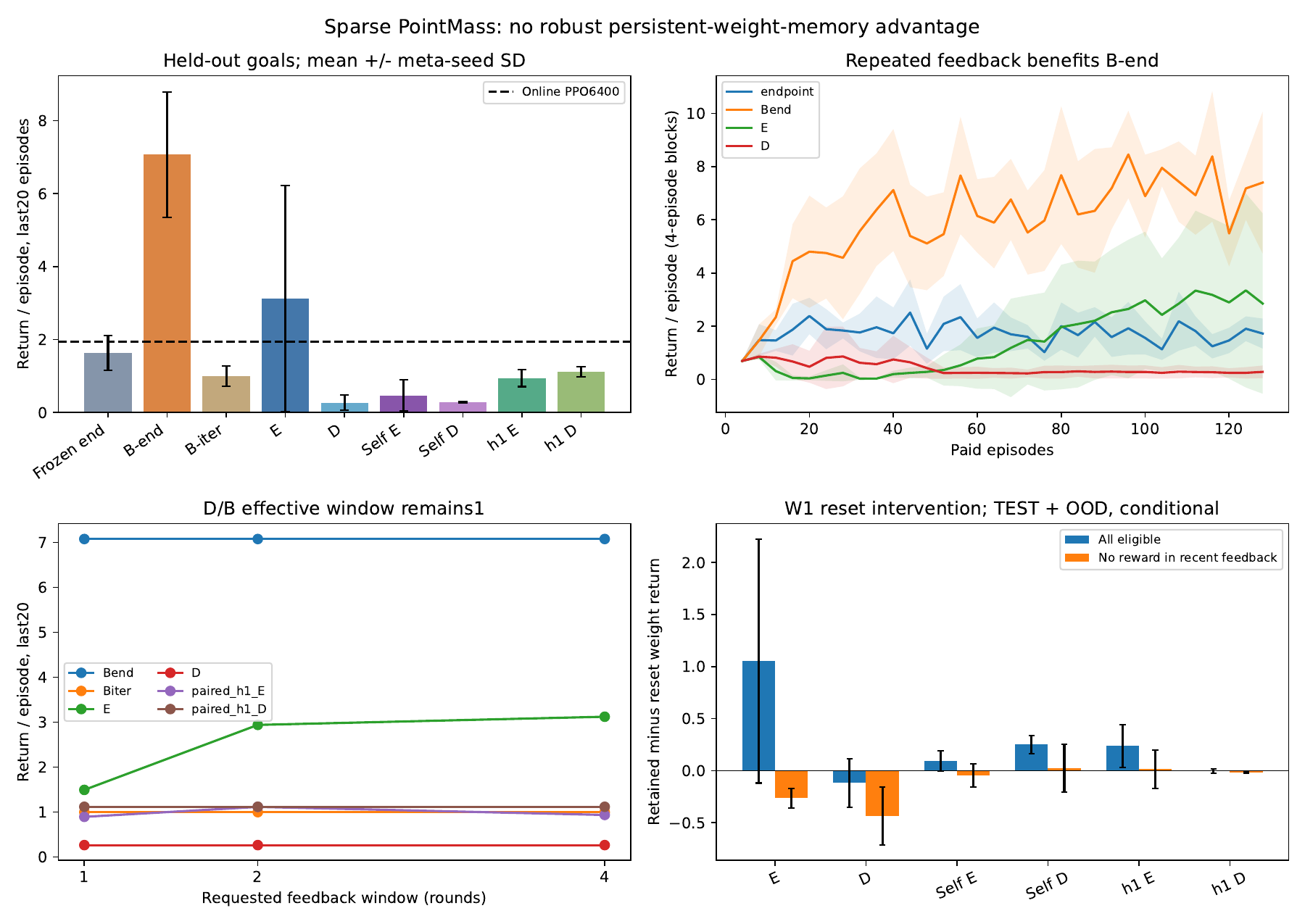}
\end{minipage}
\caption{\textbf{Constant-feedback horizon scaling and multi-round sparse exploration.} \emph{Left:} Fixed-2,000-step horizon scaling ($L \in \{50, 200, 500, 1000\}$) on Dense PointMass. \emph{Right:} Multi-round Sparse PointMass Exploration confirming active explore-then-exploit policy generation.}
\label{fig:app_horizons}
\end{center}
\vskip -0.1in
\end{figure}

\begin{figure}[h]
\begin{center}
\includegraphics[width=0.86\textwidth]{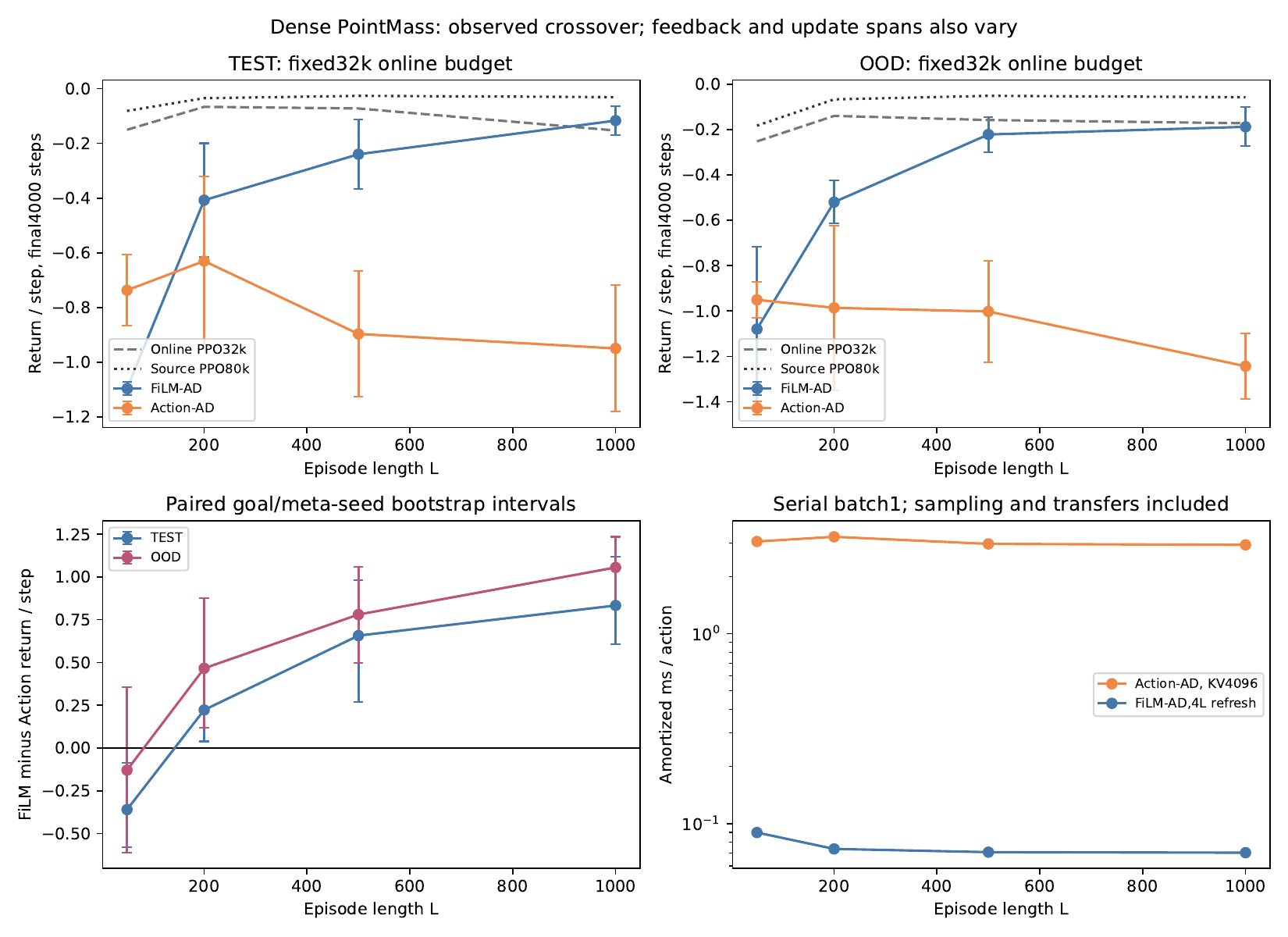}
\caption{\textbf{Fixed-4-episode ($4L$) horizon scaling and serialized latency on Dense PointMass ($L \in \{50, 200, 500, 1000\}$).} Action-AD leads only at $L=50$; Weight-Space FiLM overtakes for all $L \ge 200$ at $34\times$--$44\times$ lower serial latency.}
\label{fig:app_crossover}
\end{center}
\vskip -0.1in
\end{figure}

\paragraph{Horizon Scaling ($L \in \{50, 200, 500, 1000\}$) and Multi-Round Sparse Exploration.}
\cref{fig:app_horizons} supplements \cref{fig:decoupling_factorial} with constant-feedback (fixed 2,000-step window) horizon scaling on Dense PointMass and multi-round sparse exploration curves. Under fixed 2,000-step feedback, FiLM outperforms Action-AD across all horizons $L \in \{50, 200, 500, 1000\}$ ($-0.118$ vs.\ $-0.870$ at $L=1{,}000$); under the $4L$ protocol (\cref{fig:app_crossover}), Action-AD leads only at $L=50$ (200 steps/update) before FiLM overtakes decisively for all $L \ge 200$ at $34\times$--$44\times$ lower serial latency.

\section{Non-Stationary Task-Switch Boundary Audit}
\label{app:nonstationary}

\begin{figure}[h]
\begin{center}
\includegraphics[width=0.94\textwidth]{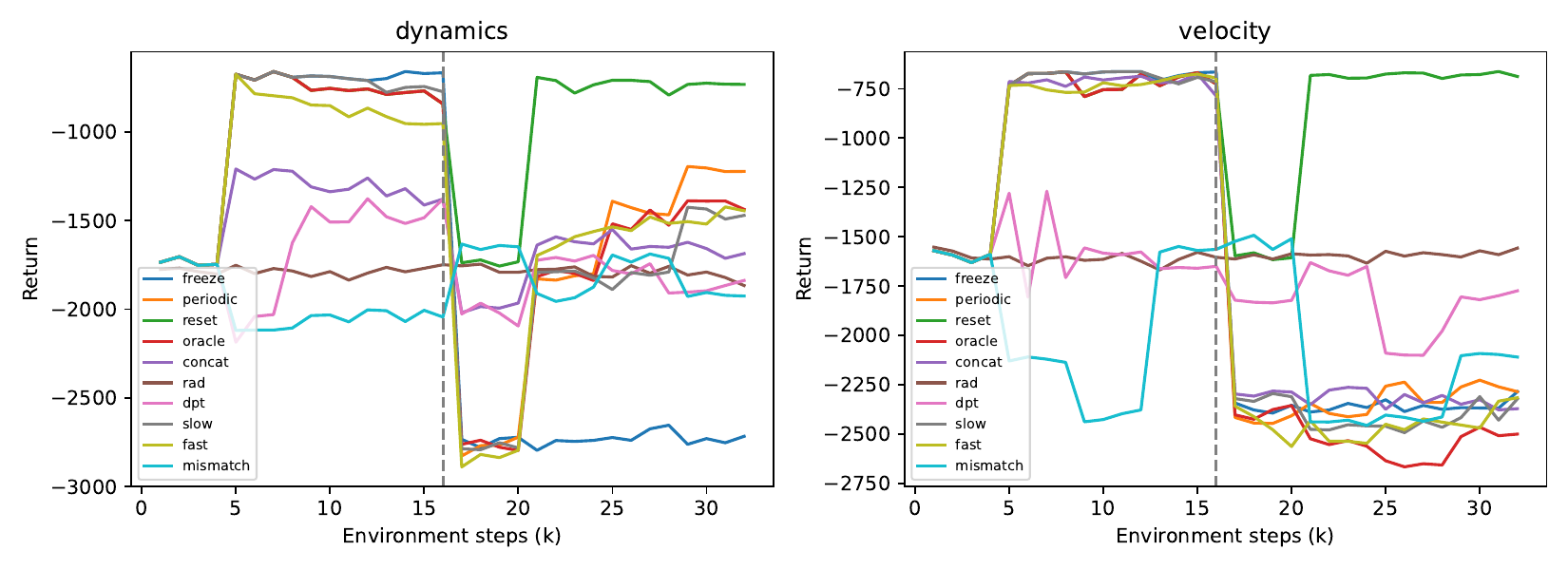}
\caption{\textbf{Non-stationary HalfCheetah-Dynamics switch audit.} Context \texttt{reset} recovers nearly $100\%$ of abrupt switches ($0$--$1/23$ unrecovered), whereas unreset sliding windows suffer self-generated OOD drift under abrupt velocity sign reversals.}
\label{fig:app_switch}
\end{center}
\vskip -0.1in
\end{figure}

\cref{fig:app_switch} evaluates Weight-Space ICRL and action-space baselines under five non-stationary HalfCheetah-Dynamics perturbations (fixed and random switch times): delayed rewards, physics-only shifts, gradual drift, abrupt velocity reversals, and joint velocity+physics switches.
Correct feedback yields large gains over mismatched feedback on delayed rewards ($+575.0$ fixed / $+618$ random) and physics-only shifts ($+1182.9$ fixed / $+1151.8$ random), and resetting the context buffer upon a switch achieves near-100\% recovery ($0/23$ unrecovered on velocity switches; $1/23$ on joint switches, $+1701.7$ to $+1751.2$ over frozen policies).
Without context resets, however, abrupt velocity sign reversals induce self-generated OOD trajectory shift in the sliding window ($7$--$8/23$ unrecovered under \texttt{periodic} refresh and negative \texttt{correct $-$ mismatch} differences on the reversal cells).
Accordingly, we do not claim unreset HalfCheetah reversals as evidence for periodic refresh; Sparse PointMass $M$-reversal (\cref{fig:decoupling_factorial}) and delayed rewards establish active refresh, while shift-triggered context reset remains open future work.

\section{PPO Continuation Threshold Crossings}
\label{app:ppo_thresholds}

\cref{tab:app_ppo_thresh} reports the threshold-crossing counts (50\%, 70\%, and 90\% of source-teacher improvement, plus exceeding teacher final return) and median 50\%-crossing sample-efficiency ratios relative to scratch PPO across all four continuation suites in \cref{sec:exp_continuation}.
Notably, the $64\times$ ratio on HalfCheetah reflects crossing the 50\% threshold immediately at the $4\text{k}$ warm-start checkpoint versus reaching it at the $256\text{k}$ evaluation horizon ($256\text{k}/4\text{k} = 64$; thus bounded by the probe and evaluation budget) on paired runs where both arms cross 50\% (Dynamics TEST $n=15$, Dynamics OOD $n=11$, Velocity OOD $n=4$; on PointMass OOD the ratio is $2.0\times$, $n=36$).
Across all four suites, Weight-Space warm starts exhibit no substantial early performance degradation (mean worst early delta $+2.2$ to $+20.6$ for FiLM and $-1.6$ to $+14.3$ for Hyper).

\begin{table}[h]
\caption{PPO continuation threshold crossings ($4\text{k} \to 256\text{k}$ interactions, 3 seeds) and 50\%-threshold sample-efficiency ratios relative to scratch PPO across all four continuation suites.}
\label{tab:app_ppo_thresh}
\vskip 0.06in
\begin{center}
\begin{small}
\begin{tabular}{llccccc}
\toprule
\textbf{Suite (Split)} & \textbf{Method} & \textbf{50\% Cross} & \textbf{70\% Cross} & \textbf{90\% Cross} & \textbf{$>$Teacher} & \textbf{50\% Ratio ($n$)} \\
\midrule
\multirow{4}{*}{HC-Dyn TEST (36)}
 & Full-Wt Hyper $\to$ PPO & 36/36 & 36/36 & \textbf{30/36} & 6/36 & 64.0$\times$ (15) \\
 & Foldable FiLM $\to$ PPO & 36/36 & 36/36 & 25/36 & 2/36 & 64.0$\times$ (15) \\
 & Retrieved $\to$ PPO \emph{(oracle)} & 36/36 & 36/36 & 30/36 & 15/36 & 64.0$\times$ (15) \\
 & Scratch PPO & 15/36 & 0/36 & 0/36 & 0/36 & 1.0$\times$ (15) \\
\midrule
\multirow{4}{*}{HC-Dyn OOD (24)}
 & Full-Wt Hyper $\to$ PPO & 24/24 & \textbf{23/24} & \textbf{19/24} & \textbf{6/24} & 64.0$\times$ (11) \\
 & Foldable FiLM $\to$ PPO & 24/24 & 21/24 & 15/24 & \textbf{6/24} & 64.0$\times$ (11) \\
 & Retrieved $\to$ PPO \emph{(oracle)} & 22/24 & 21/24 & 15/24 & 6/24 & 64.0$\times$ (11) \\
 & Scratch PPO & 11/24 & 2/24 & 0/24 & 0/24 & 1.0$\times$ (11) \\
\midrule
\multirow{4}{*}{HC-Vel OOD (12)}
 & Full-Wt Hyper $\to$ PPO & 12/12 & 12/12 & \textbf{11/12} & \textbf{8/12} & 64.0$\times$ (4) \\
 & Foldable FiLM $\to$ PPO & 12/12 & 12/12 & 10/12 & 4/12 & 64.0$\times$ (4) \\
 & Retrieved $\to$ PPO \emph{(oracle)} & 12/12 & 12/12 & 12/12 & 9/12 & 64.0$\times$ (4) \\
 & Scratch PPO & 4/12 & 0/12 & 0/12 & 0/12 & 1.0$\times$ (4) \\
\midrule
\multirow{4}{*}{PointMass OOD (36)}
 & Full-Wt Hyper $\to$ PPO & 36/36 & 36/36 & 36/36 & 36/36 & 2.0$\times$ (36) \\
 & Foldable FiLM $\to$ PPO & 36/36 & 36/36 & 36/36 & 36/36 & 2.0$\times$ (36) \\
 & Retrieved $\to$ PPO \emph{(oracle)} & 36/36 & 36/36 & 36/36 & 36/36 & 2.0$\times$ (36) \\
 & Scratch PPO & 36/36 & 36/36 & 36/36 & 36/36 & 1.0$\times$ (36) \\
\bottomrule
\end{tabular}
\end{small}
\end{center}
\vskip -0.1in
\end{table}

\section{Zero-Bank Policy Synthesis vs.\ Teacher-Bank Retrieval}
\label{app:synthesis}

\begin{figure}[h]
\begin{center}
\includegraphics[width=0.90\textwidth]{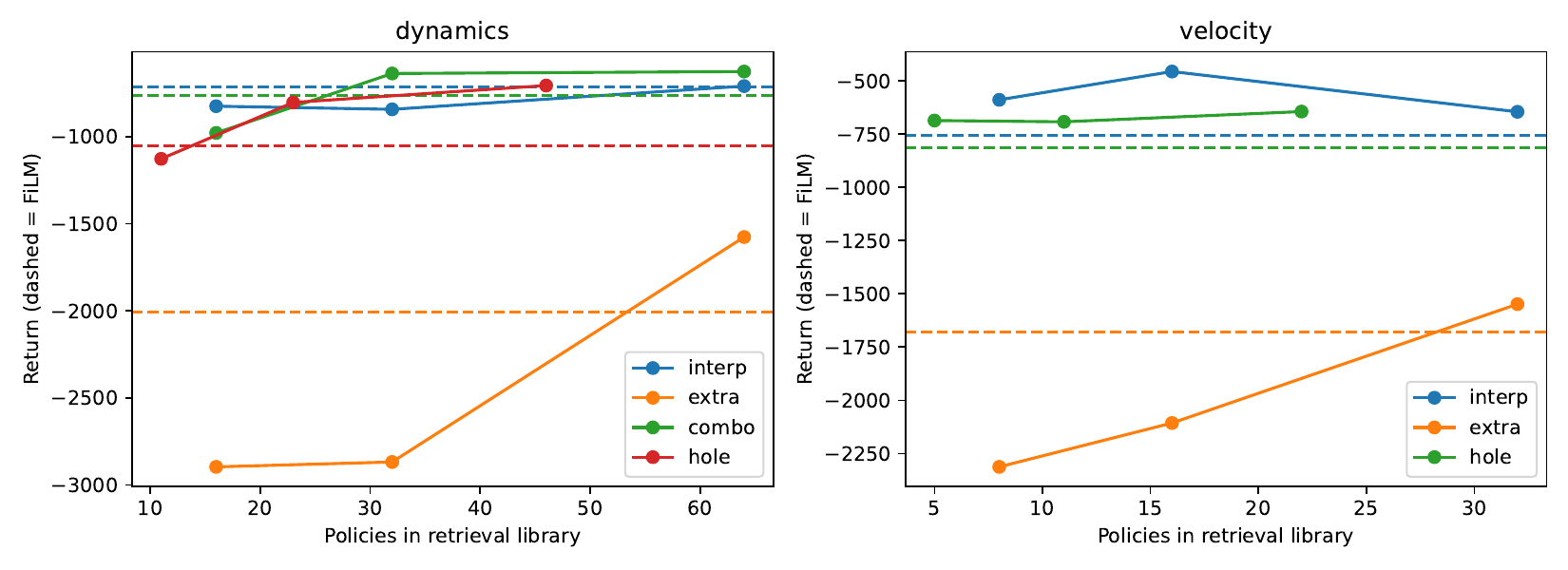}
\caption{\textbf{Zero-bank policy synthesis vs.\ teacher-bank retrieval and unaligned linear weight interpolation.} Dashed lines show Weight-Space FiLM (zero stored teacher checkpoints); curves sweep library size.}
\label{fig:app_comp}
\end{center}
\vskip -0.1in
\end{figure}

\cref{fig:app_comp} and \cref{tab:app_comp} compare zero-bank Weight-Space synthesis against ground-truth nearest-neighbor teacher retrieval, learned-retriever selection over a stored bank of all training teachers, and unaligned linear weight interpolation across 12 unseen tasks per split (interpolation \texttt{interp}, extrapolation \texttt{extra}, compositional dynamics \texttt{combo}, and interior \texttt{hole}).
Storing the full teacher bank with a learned retriever achieves higher returns across all five splits in \cref{tab:app_comp}.
Nevertheless, without storing \emph{any} teacher library, Weight-Space FiLM consistently outperforms unaligned linear weight interpolation by $+73.5$ to $+656.9$ across four of five splits (and beats ground-truth nearest-neighbor retrieval on Dynamics \texttt{interp}, $-715.7$ vs.\ $-757.4$), demonstrating meaningful learned parameter-space structure without bank storage.

\begin{table}[h]
\caption{Zero-bank policy synthesis vs.\ bank retrieval and unaligned linear weight interpolation (12 tasks/split, 4k probe).}
\label{tab:app_comp}
\vskip 0.06in
\begin{center}
\begin{small}
\begin{tabular}{llcccccc}
\toprule
\textbf{Suite} & \textbf{Split} & \textbf{FiLM (No Bank)} & \textbf{Concat} & \textbf{MT-BC} & \textbf{GT Nearest} & \textbf{Learned Retr.} & \textbf{Lin.\ Interp.} \\
\midrule
Dynamics & \texttt{interp} & $-715.7$ & $-1090.7$ & $-1757.2$ & $-757.4$ & $\mathbf{-710.6}$ & $-789.2$ \\
Dynamics & \texttt{combo} & $-764.6$ & $-1126.9$ & $-1626.3$ & $\mathbf{-597.2}$ & $-627.0$ & $-957.7$ \\
Dynamics & \texttt{extra} & $-2007.3$ & $-2396.4$ & $-3375.5$ & $\mathbf{-1264.3}$ & $-1576.8$ & $-2279.2$ \\
Velocity & \texttt{interp} & $-755.0$ & $-735.8$ & $-1589.9$ & $\mathbf{-283.9}$ & $-645.4$ & $-688.4$ \\
Velocity & \texttt{extra} & $-1678.2$ & $-2167.4$ & $-3281.0$ & $\mathbf{-1183.5}$ & $-1548.5$ & $-2335.1$ \\
\bottomrule
\end{tabular}
\end{small}
\end{center}
\vskip -0.1in
\end{table}

\section{Training Recipe, Suboptimal Sources, and Cross-Source SAC Ablations}
\label{app:recipe}

\paragraph{Pure Trajectory Loss Recipe.}
Across 3 paired seeds with identical 4k probing, pure trajectory Gaussian Action-NLL achieves \textbf{$-879.6$} (Dynamics) and \textbf{$-977.5$} (Velocity), decisively outperforming deterministic Action-MSE ($-1424.2$ / $-1857.2$) and matching or exceeding privileged teacher-distribution Action-KL ($-1092.7$ / $-1063.7$). Single-seed sources (\texttt{single101/202}: $-931.2 / -803.4$ Dynamics; $-1090.4 / -1189.4$ Velocity) and mixed-probe sampling (\texttt{probe}: $-790.8$ Dynamics) confirm robustness across data-collection recipes.

\begin{figure}[h]
\begin{center}
\includegraphics[width=0.86\textwidth]{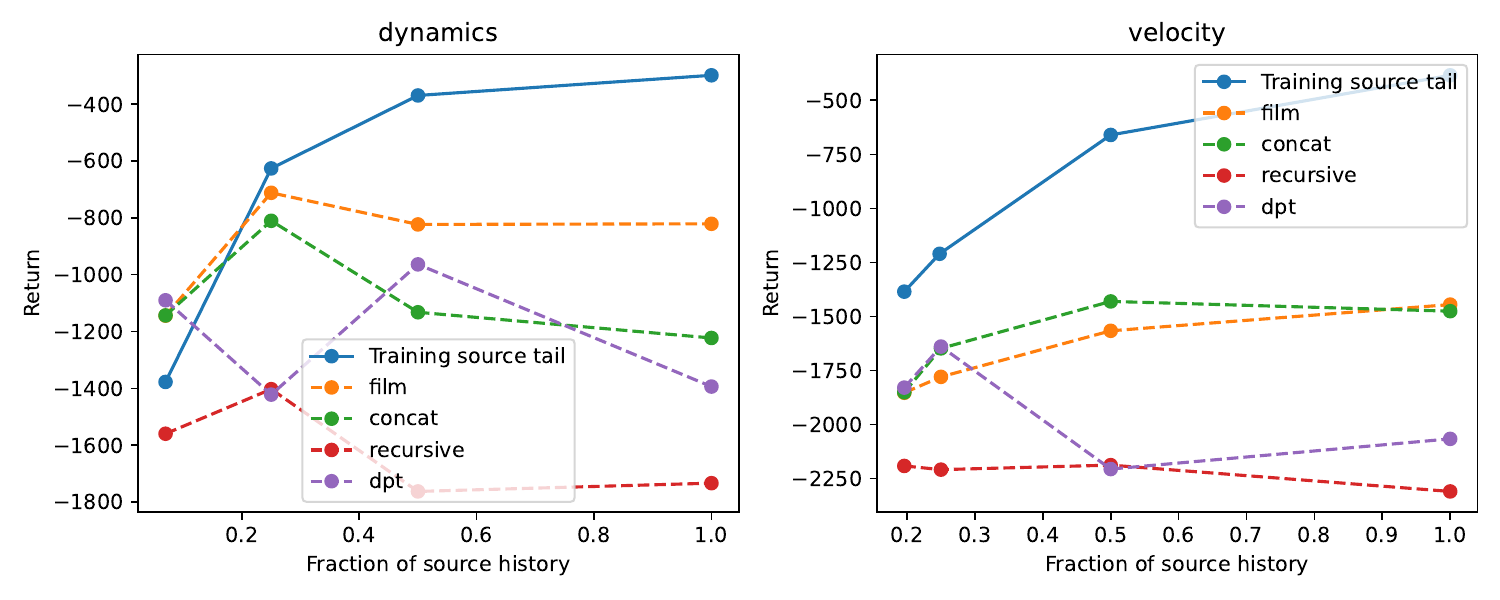}
\caption{\textbf{Suboptimal source truncation.} Weight-Space policy generation degrades gracefully across truncated source-teacher quality levels.}
\label{fig:app_trunc}
\end{center}
\vskip -0.1in
\end{figure}

\paragraph{Suboptimal Source Truncation.}
\label{app:suboptimal}
\cref{fig:app_trunc} evaluates Weight-Space ICRL when truncating source PPO histories to early suboptimal checkpoints (25.4\%, 38.4\%, 77.3\%, 95.1\%, and 100\% of full teacher improvement). Performance scales smoothly with source quality and retains consistent relative margins over action-space baselines even when converged experts are removed.

\paragraph{Continuous SAC Source-Algorithm Generalization.}
\label{app:sac}
\cref{tab:sac_cont} summarizes 45 completed student models trained on 456 Continuous SAC \citep{haarnoja2018sac} source histories (3 meta-seeds, 32k budget). Across all six PointMass, Velocity, and Dynamics splits, Weight-Space FiLM consistently outperforms Action-AD, confirming optimizer-agnostic transfer beyond PPO.

\begin{table}[h]
\caption{Continuous SAC source-algorithm distillation (3 meta-seeds $\pm$ SD, last-4k return at 32k steps; 45 students).}
\label{tab:sac_cont}
\vskip 0.06in
\begin{center}
\begin{small}
\begin{tabular}{llcc}
\toprule
\textbf{Suite} & \textbf{Method} & \textbf{TEST} & \textbf{OOD} \\
\midrule
\multirow{3}{*}{PointMass}
 & Action-AD & $-157.8 \pm 8.2$ & $-186.4 \pm 27.3$ \\
 & FiLM (\texttt{selfE}) & $-155.2 \pm 79.2$ & $-162.3 \pm 54.2$ \\
 & \textbf{FiLM (\texttt{endpoint})} & $\mathbf{-117.2 \pm 11.7}$ & $\mathbf{-127.1 \pm 27.9}$ \\
\midrule
\multirow{3}{*}{Velocity}
 & Action-AD & $-1760.2 \pm 42.0$ & $-3357.0 \pm 19.4$ \\
 & FiLM (\texttt{B-end}) & $-1382.0 \pm 17.9$ & $-3106.6 \pm 244.6$ \\
 & \textbf{FiLM (\texttt{selfE})} & $\mathbf{-1378.8 \pm 23.1}$ & $\mathbf{-2719.1 \pm 106.1}$ \\
\midrule
\multirow{3}{*}{Dynamics}
 & Action-AD & $-2235.1 \pm 54.2$ & $-1463.6 \pm 26.6$ \\
 & FiLM (\texttt{B-end}) & $-2037.8 \pm 86.0$ & $-1260.9 \pm 86.9$ \\
 & \textbf{FiLM (\texttt{selfE})} & $\mathbf{-1956.3 \pm 39.0}$ & $\mathbf{-1240.7 \pm 55.7}$ \\
\bottomrule
\end{tabular}
\end{small}
\end{center}
\vskip -0.1in
\end{table}

\section{Discrete Gridworld Boundary: Dark Room}
\label{app:darkroom}

\begin{figure}[h]
\begin{center}
\includegraphics[width=0.90\textwidth]{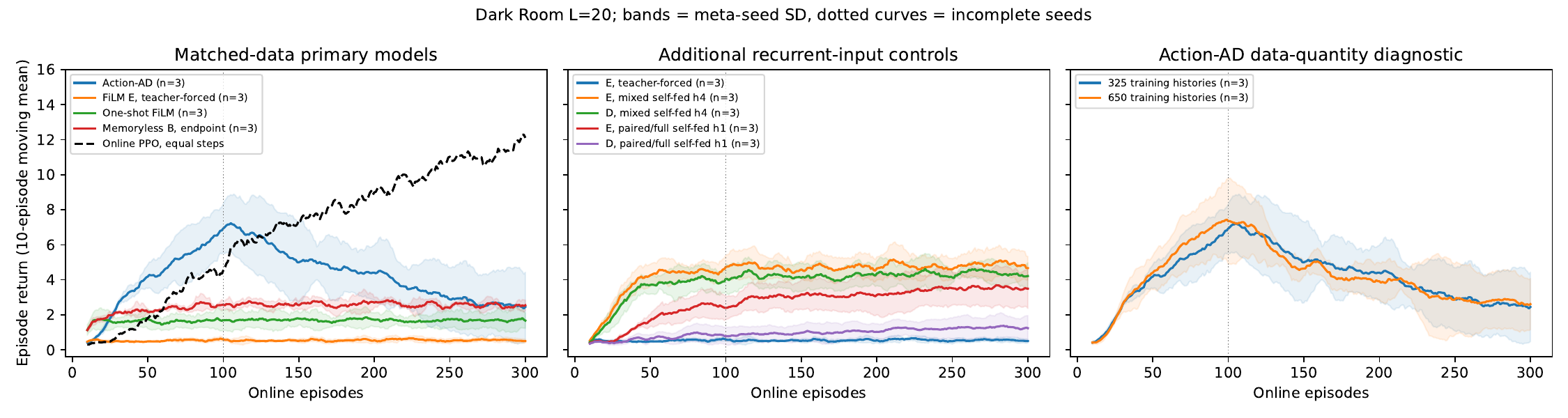}
\caption{\textbf{Dark Room ($L=20$, 300 episodes, 3 meta-seeds) diagnostic.} Short-horizon discrete grid search requiring rapid within-episode belief tracking favors step-level sequence models.}
\label{fig:darkroom}
\end{center}
\vskip -0.1in
\end{figure}

To test the short-horizon discrete regime of \citet{laskin2023algorithm}, we evaluated 52 models on \textbf{Dark Room} ($9\times 9$ grid, $L=20$, 5 discrete actions, 65/8/8 train/val/test goals, 5,637-param Categorical MLP) using both 4-env PPO and clean single-stream \textbf{Discrete SAC} histories (373 streams, $15.13$ TEST final, $90.8\%$ success; \cref{fig:darkroom}).
On clean single-stream Discrete SAC Dark Room (3 meta-seeds), full-context \texttt{Action-AD} achieves \textbf{$7.225$} (episodes 81--100) and stays stable at \textbf{$7.088$} through episodes 281--300, substantially outperforming stateless \texttt{self-fed FiLM E} ($1.877 / 2.115$).
Conversely, on longer-horizon Key-to-Door ($L=50$), \texttt{self-fed FiLM E} slightly exceeds \texttt{Action-AD} ($0.709 / 0.777$ vs.\ $0.585 / 0.681$).
Short-horizon discrete search requiring rapid within-episode belief tracking thus remains an action-space home-turf regime.

\section{Direct Weight-Space Model Calibration (348 Runs) and Weight DAgger}
\label{app:theta}

\begin{figure}[h]
\begin{center}
\includegraphics[width=0.88\textwidth]{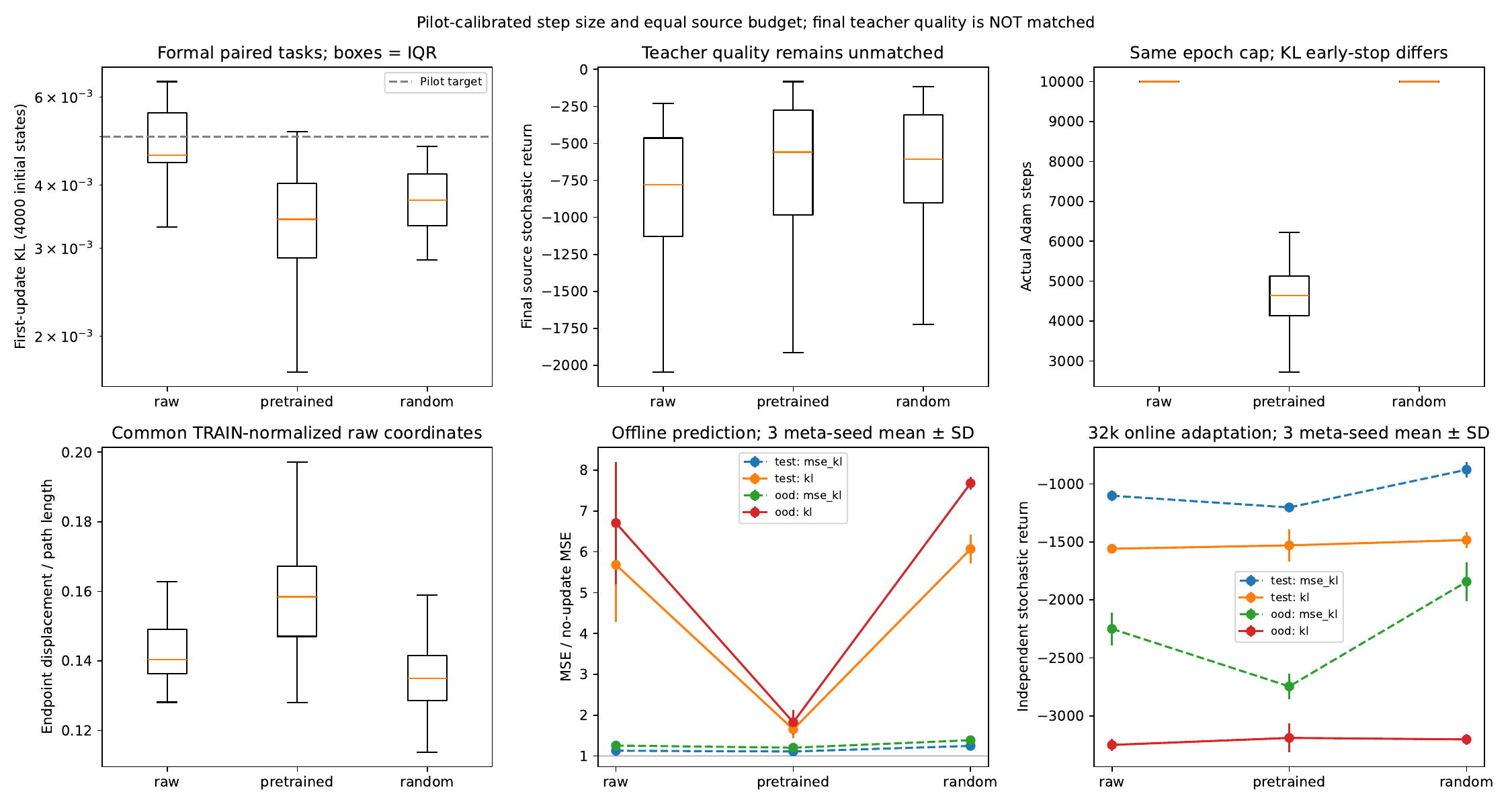}
\caption{\textbf{348-run pretrained weight-space (\emph{Theta}) and direct weight-regression diagnostic.} Direct unaligned weight regression collapses in closed-loop control, motivating end-to-end behavioral Action-NLL over a shared learnable base.}
\label{fig:theta_ablation}
\end{center}
\vskip -0.1in
\end{figure}

Before adopting pure trajectory Action-NLL over a shared learnable base, we tested pretrained weight-space foundation models (\emph{Theta}; \citet{weightspacelabs2026theta}) and direct weight-to-weight recursion across \textbf{348 calibrated runs} spanning LoRA ranks, prompt formats, teacher-weight regression, and behavioral losses (\cref{fig:theta_ablation}).
Pretrained weight models matched or trailed randomly initialized counterparts under Weight-MSE and raw-weight recursion, and collecting 128 corrective PPO trajectories (16.4M steps) for Weight-Space DAgger \citep{ross2011dagger} failed to stabilize long-horizon raw-weight drift ($-1082.8 \to -1361.8$).
While potential confounders such as teacher-quality mismatch may also contribute alongside parameter permutation symmetry, removing raw-weight inputs and training end-to-end with behavioral Action-NLL over a shared learnable base $\theta_{\text{base}}$ resolved closed-loop instability cleanly.

\section{Protocol Hygiene, Bootstrap Specification, Timing Setup, and Hyperparameters}
\label{app:hygiene}

\paragraph{Split Hygiene and Normalization.}
Across all benchmarks, train, validation, \texttt{TEST}, and \texttt{OOD} tasks are strictly disjoint and programmatically verified with zero overlap. Observation and reward normalization statistics are computed exclusively on training splits. Source-quality gates are enforced prior to offline training.

\paragraph{Hierarchical Paired Bootstrap and Multiple-Testing Correction.}
All primary confidence intervals in \cref{tab:main_sealed,tab:misalignment,tab:app_selection} use \textbf{50,000-resample joint task$\times$seed paired bootstrap}: in each bootstrap replicate, we independently resample $S=5$ meta-seeds with replacement and $N=45$ evaluation tasks with replacement, preserving the exact pairing between competing methods evaluated on identical resampled $(\text{seed}, \text{task})$ cells (avoiding naive $N \times S$ pseudo-replication).
For the 15 prespecified primary comparisons in \cref{tab:main_sealed}, we apply Bonferroni correction ($\alpha_{\text{sim}} = 0.05/15$) to the two-sided percentile bootstrap intervals to construct simultaneous 95\% CIs.

\paragraph{Exclusive Batch-1 Serial Timing Protocol.}
All latencies in \cref{tab:main_sealed} and \cref{tab:app_msweep} are timed on a dedicated GPU/CPU node with zero competing workloads, using batch size 1, explicit CUDA stream synchronization around every forward pass and policy update, warm-up passes excluded, and identical Python/MuJoCo environment wrappers. Both controller-only time (policy inference + amortized context encoding and weight folding) and end-to-end time (including environment stepping) are reported.

\paragraph{Architecture Hyperparameters.}
All Weight-Space generators share the same hierarchical Transformer encoder ($d=128$, 4 layers, 4 heads, feedforward width 256) and two-layer $\tanh$ Gaussian MLP actor base ($64 \to 64$, 5,708 parameters on HalfCheetah, 18--23\,KB serialized). Action-DPT and Action-AD baselines match context capacity, training data, and optimization schedules; RAD uses the official recurrent memory-compression implementation of \citet{ma2026rad}.

\end{document}